\documentclass[10pt,twocolumn,letterpaper]{article}

\usepackage[pagenumbers]{cvpr}        % Review submission
\usepackage{booktabs}
\usepackage{xcolor}
\usepackage{multirow}
\usepackage{colortbl}
\usepackage{graphicx}

\usepackage{cuted}
\usepackage{caption}
\definecolor{cvprblue}{rgb}{0.21,0.49,0.74}
\usepackage[
    pagebackref,
    breaklinks,
    colorlinks,
    allcolors=cvprblue
]{hyperref}

\def\confName{CVPR}
\def\confYear{2027}

\title{MotionRelay: Real-Time Generation and Continuous Execution of Long-Horizon Humanoid Motions}

\author{
    Gui Yuwei$^{1,2,3}$ \quad
    Shuai Yuan$^{2,3}$ \quad
    Siyuan Meng$^{3}$ \quad
    Wenhao Cui$^{3,\dagger}$ \\
    Ruibing Hou$^{1,\dagger}$ \quad
    Bingpeng Ma$^{2}$ \quad
    Shiguang Shan$^{1,2}$ \\[0.5em]
    $^{1}$Key Laboratory of Intelligent Information Processing, \\
    Institute of Computing Technology (ICT), Chinese Academy of Sciences (CAS) \\
    $^{2}$University of Chinese Academy of Sciences \quad
    $^{3}$Noetix Robotics \\[0.4em]
    {\small\texttt{\{guiyuwei26,yuanshuai261\}@mails.ucas.ac.cn}} \\
    {\small\texttt{\{siyuan.meng,wenhaocui\}@noetixrobotics.com}} \\
    {\small\texttt{\{houruibing,sgshan\}@ict.ac.cn},
    \texttt{bpma@ucas.ac.cn}}
}

\begin{document}

\maketitle
\begingroup
\renewcommand{\thefootnote}{\fnsymbol{footnote}}
\footnotetext[2]{Corresponding authors.}
\endgroup

%%%%%%%%% TEASER

\begin{strip}
    \centering
    \includegraphics[width=\linewidth]{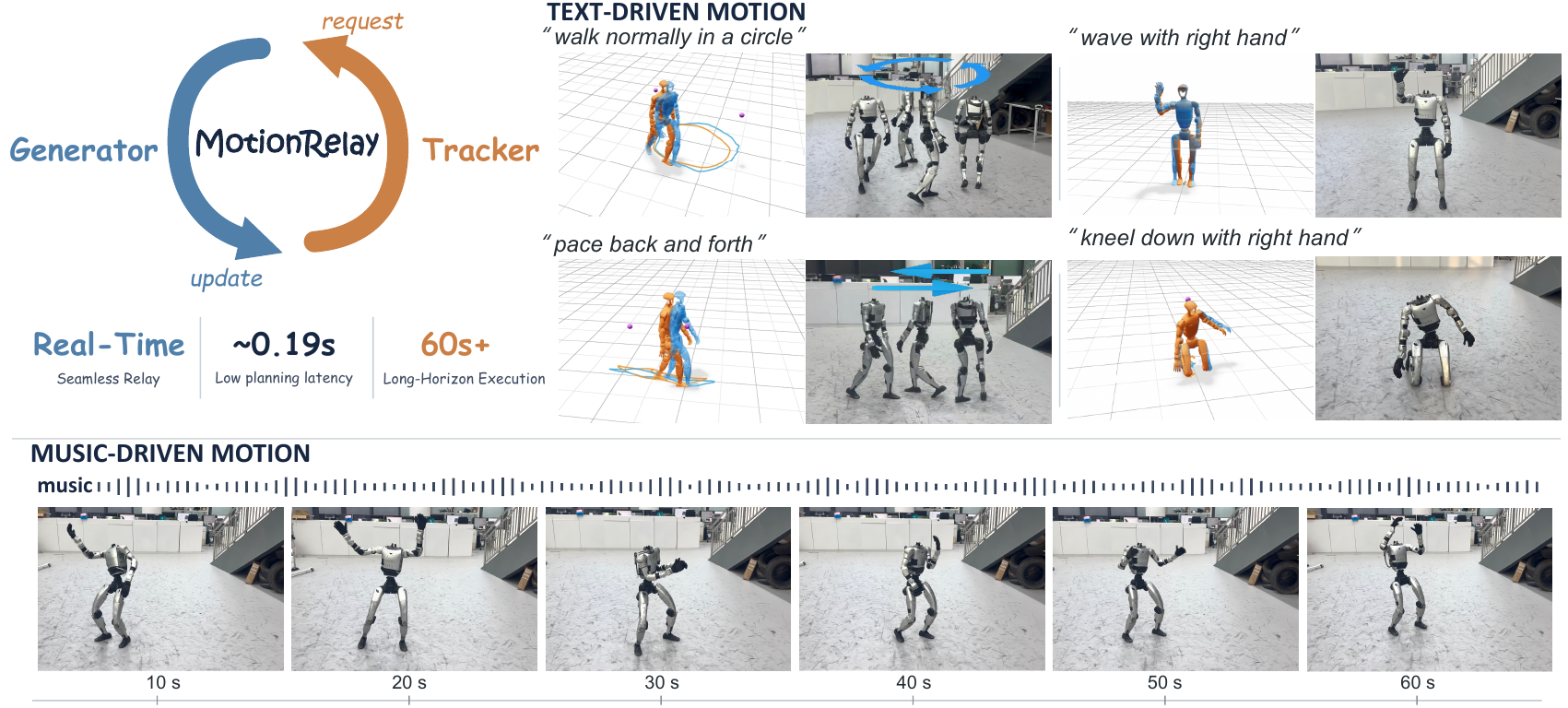}
    \captionsetup{hypcap=false}
    \captionof{figure}{
        % \textbf{MotionRelay enables real-time, continuous humanoid motion generation and whole-body execution conditioned on text or music.}
        % Through an asynchronous generator--tracker relay, it supports diverse behaviors, seamless motion transitions, and long-horizon execution in both simulation and on a physical Unitree G1 humanoid.
        % Using four-step generation with ~0.19 s latency, MotionRelay sustains uninterrupted execution for over one minute.
        \textbf{MotionRelay enables real-time, continuous generation and whole-body execution of humanoid motions conditioned on text or music.} Its asynchronous generator–tracker relay supports diverse behaviors and seamless transitions in simulation and on a physical Unitree G1 humanoid. With  ~0.19 s of latency per four-step generation, MotionRelay sustains uninterrupted execution for over one minute.
    }
    \label{fig:teaser}
    \captionsetup{hypcap=true}
\end{strip}

%%%%%%%%% ABSTRACT
\begin{abstract}
Recent advances in multimodal motion generation and whole-body control have enabled humanoid robots to perform expressive motions conditioned on text or music. However, generating an entire reference trajectory before execution delays motion onset and prevents the robot from responding to new commands mid-motion. Generating reference segments  concurrently with tracking reduces startup latency, but each segment must arrive before the execution buffer runs out and continue smoothly from already committed frames. We present MotionRelay, an online framework that coordinates concurrent motion generation and whole-body tracking across segment boundaries and command switches. Its Execution-Aligned Relay synchronizes newly generated segments with the advancing execution timeline while preserving committed frames. Variable-prefix training promotes coherent continuation, and four-step flow distillation enables low-latency synthesis. In simulation, MotionRelay substantially reduces boundary discontinuities at segment boundaries while maintaining motion quality and tracking stability. On a physical Unitree G1 humanoid, MotionRelay enables smooth motion transitions in response to real-time text commands and uninterrupted tracking of minute-long music-driven performance.
\end{abstract}

%%%%%%%%% INTRODUCTION

\section{Introduction}
\label{sec:intro}

Recent advances in generative motion modeling and whole-body control have enabled humanoid robots to perform diverse motions conditioned on text or music~\cite{Xie2026TextOp,Jiang2025UniAct,Huang2026OMG}. Conventional offline pipelines synthesize the entire reference trajectory before the robot begins tracking it~\cite{Serifi2024RobotMDM,Yue2026RLPF}. For long-horizon motions, this delays execution and prevents the robot from responding to new commands as it moves. An online pipeline can begin tracking as soon as the first motion segment is available and generate subsequent segments in parallel as new commands arrive.

However, an online generation-tracking pipeline introduces two core challenges: maintaining motion coherence and ensuring uninterrupted execution. \textit{Maintaining coherence} requires each new segment to evolve naturally from preceding motions while reflecting the current command, ensuring seamless continuity across segment boundaries. \textit{Ensuring uninterrupted execution} requires that the generator replenish the reference buffer as the tracking policy consumes it. Since tracking continues during synthesis, each incoming segment must also align with the advancing execution timeline, while remaining temporally aligned with reference frames already committed for execution~\cite{Black2025RTC}.

Existing approaches address these requirements separately.  \textit{On the generation side}, streaming autoregressive and diffusion models improve long-horizon motion coherence~\cite{Xiao2025MotionStreamer,Zhao2025DartControl,Jiang2025UniAct}. However, sequential autoregressive decoding and multi-step diffusion sampling incur per-segment latency, risking buffer starvation.  \textit{On the execution side}, methods such as ReactiveBFM~\cite{Chen2026ReactiveBFM} blend incoming segments with active references over an overlap window. 
When the trajectories diverge, blending may revise frames already committed for execution, introducing physical discontinuities. Addressing this gap requires generating segments within strict latency budgets and integrating them smoothly without perturbing committed frames.

To this end, we present \textbf{MotionRelay}, an online framework for real-time, long-horizon humanoid motion generation and execution. At its core, \textbf{Execution-Aligned Relay (EAR)} coordinates asynchronous reference updates between the motion generator and the tracking policy. Before each generation cycle, EAR locks the upcoming reference frames already committed for execution and conditions the generator on them as a prefix~\cite{Black2025RTC,Black2025Training,Liu2026Native}. When the new segment arrives, EAR aligns it with the current execution timestep and blends it with the active trajectory only beyond the committed prefix. This preserves the values and timing of committed frames while smoothing the transition into the new segment.

EAR imposes two key requirements on the motion generator: it must produce coherent continuations from prefixes of varying lengths while delivering each segment before buffer depletion. To address these, \textbf{Continuation-Aware Generation (CAG)} trains the generator using randomly sampled prefix lengths and incorporates its self-predicted rollouts as motion history, effectively reducing exposure bias during autoregressive online extension~\cite{Bengio2015ScheduledSampling,Huang2025SelfForcing}. Furthermore, \textbf{Trajectory-Guided Distillation (TGD)} distills a multi-step flow-matching model into a four-step generator by supervising both the endpoints and intermediate states along the teacher's sampling trajectories~\cite{Salimans2022ProgressiveDistillation,Luo2025TDM}.

We evaluate MotionRelay in simulation and on a physical Unitree G1 humanoid under  text and music conditioning. In simulation, MotionRelay achieves high-quality, long-horizon generation with four sampling steps per segment, substantially reducing discontinuities at segment boundaries while maintaining tracking stability. On the Unitree G1, MotionRelay enables smooth transitions in response to text commands issued during execution and uninterrupted whole-body tracking of minute-long music-driven performances.

%%%%%%%%% RELATED WORK
\section{Related Work}
\label{sec:Related Work}
\begin{figure*}[t]
    \centering
    \includegraphics[width=0.95\textwidth]{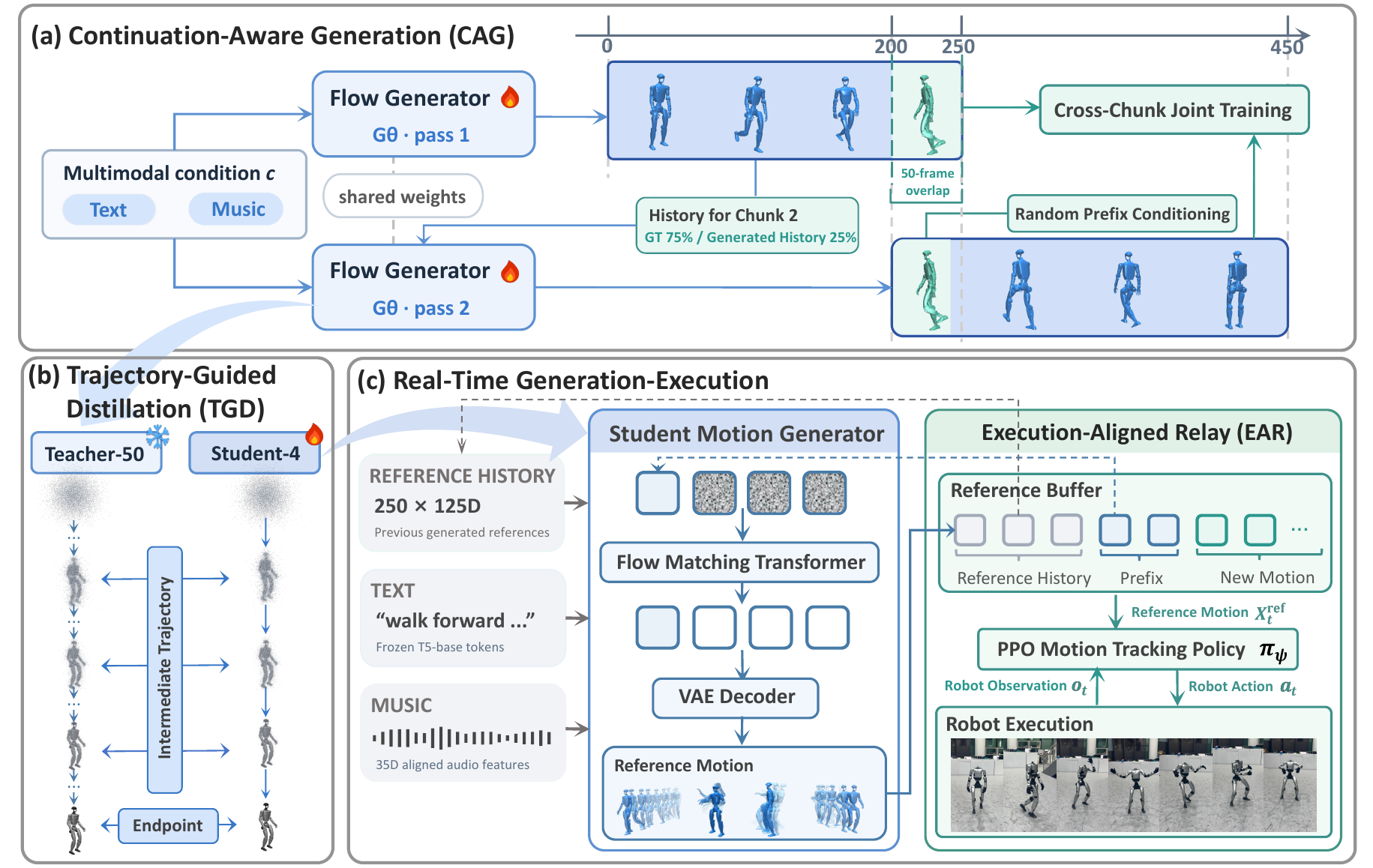}
    \caption{\textbf{Overview of MotionRelay.} (a) Continuation-Aware Generation (CAG) learns coherent motion continuation through random prefix conditioning and cross-chunk training with predicted history. (b) Trajectory-Guided Distillation (TGD) distills a multi-step teacher into a few-step student through endpoint and intermediate trajectory supervision. (c) Real-time motion generation and execution, where the student generator asynchronously produces motion references conditioned on history and multimodal inputs, while Execution-Aligned Relay (EAR) coordinates reference updates and continuous robot tracking.}
    \label{fig:framework}
\end{figure*}

\textbf{Humanoid Motion Generation and Execution.}
Recent advances in reinforcement learning-based whole-body tracking~\cite{Luo2023PHC,He2024OmniH2O,Luo2026SONIC} have enabled humanoid robots to execute diverse reference motions. Building on these capabilities, generator–tracker frameworks~\cite{Serifi2024RobotMDM,Yue2026RLPF,Huang2026OMG} integrate high-level motion generation with low-level tracking policies to produce whole-body behaviors under multimodal conditions. Recent efforts further extend these frameworks toward online execution through streaming generation and buffered execution~\cite{Xie2026TextOp,Jiang2025UniAct}, as well as asynchronous replanning~\cite{Chen2026ReactiveBFM}. In parallel, VLA policies have explored execution-aware action chunking to improve the coordination between action generation and execution~\cite{Black2025RTC,Black2025Training,Liu2026Native}.
Despite these advances, incorporating execution constraints into long-horizon multimodal humanoid motion generation remains underexplored. Unlike action-chunked VLA policies, continuous whole-body motion generation must jointly ensure long-horizon coherence, physical consistency, and synchronization with ongoing tracking. Addressing these challenges is crucial for smooth and uninterrupted humanoid execution.

\noindent
\textbf{Long-Horizon Motion Generation.}
Conditional motion generation has been widely studied for synthesizing expressive motions from high-level inputs. Autoregressive methods~\cite{Zhang_2023_CVPR,Siyao_2022_CVPR,Yang2025UniMuMo} generate motions through sequential prediction, while diffusion-based methods~\cite{Tevet2023MDM,Zhang2024MotionDiffuse,ijcai2024p120} capture complex motion distributions through iterative denoising. To extend generation to longer horizons, streaming methods~\cite{Zhao2025DartControl,Xiao2025MotionStreamer} progressively synthesize future motions from historical context,  whereas  hierarchical and composition approaches~\cite{Tseng_2023_CVPR,Shafir2024DoubleTake,Barquero_2024_CVPR,Li_2024_CVPR} promote temporal coherence across motion segments. However, autoregressive continuation remains susceptible to error accumulation from self-generated histories. Recent approaches address this issue by leveraging continuous latent representations and training strategies that expose models to their own predictions~\cite{Zhao2025DartControl,Xiao2025MotionStreamer,Li2026TriangularResampling}.
Building on these advances, MotionRelay extends long-horizon motion generation to continuous humanoid execution.

%%%%%%%%% METHOD
\section{Method}

\subsection{Problem Formulation and Overview}
\label{sec:problem_formulation}
We study the problem of real-time, long-horizon humanoid motion generation and execution conditioned on natural language and music. As illustrated in Fig.~\ref{fig:framework}, MotionRelay contains three complementary components. At its core, Execution-Aligned Relay (EAR) coordinates asynchronous motion generation with continuous robot execution, preserving temporal consistency between generated references and the advancing execution timeline. To support this mechanism, Continuation-Aware Generation (CAG) enables seamless motion continuation across chunks under committed-prefix constraints, while Trajectory-Guided Distillation (TGD) reduces generation latency via efficient few-step inference.

\vspace{0.5\baselineskip}
\noindent
\textbf{Chunk-wise Motion Generation.}
We formulate long-horizon motion generation as a chunk-wise autoregressive process. Given a multimodal condition \(\mathbf{c}\), a motion history \(\mathbf{H}\in\mathbb{R}^{L_h\times d}\), and an optional known motion prefix \(\mathbf{P}\in\mathbb{R}^{L_p\times d}\), the generator produces a motion chunk \(\hat{\mathbf{X}}\in\mathbb{R}^{L\times d}\):
\begin{equation}
\hat{\mathbf{X}} = G_\theta(\boldsymbol{\epsilon},\mathbf{c},\mathbf{H},\mathbf{P}),
\label{eq:chunk_generation}
\end{equation}
where $\boldsymbol{\epsilon}\sim\mathcal{N}(\mathbf{0},\mathbf{I})$ denotes the initial noise, and $L_h$, $L_p$, and $L$ are the respective sequence lengths. 
The motion history provides temporal context for generation, whereas the known prefix specifies future motion references that must be preserved during continuation.
We develop CAG to enhance continuation coherence under such prefix constraints and TGD to enable efficient, low-latency generation.

\vspace{0.5\baselineskip}
\noindent
\textbf{Reference-based Motion Tracking.}
Generated motion chunks are progressively integrated into a shared, time-indexed reference buffer, from which the humanoid continuously retrieves future motion references for execution. At each control step \(t\), a tracking policy \(\pi_\psi\) generates the robot action according to:
\begin{equation}
\mathbf{a}_t =
\pi_\psi\left(
\mathbf{o}_t,
\mathbf{X}_t^{\mathrm{ref}}
\right),
\label{eq:motion_tracking}
\end{equation}
where $\mathbf{o}_t$ denotes the robot observation and $\mathbf{X}_t^{\mathrm{ref}}$ represents reference motion information retrieved from the buffer. To maintain uninterrupted execution during asynchronous chunk generation, we introduce EAR that coordinates the preservation of committed references, temporal alignment with ongoing execution, and smooth blending of newly generated motions.

\subsection{Execution-Aligned Relay}
\label{sec:ear}
\begin{figure}[t]
    \centering
    \includegraphics[width=\columnwidth]{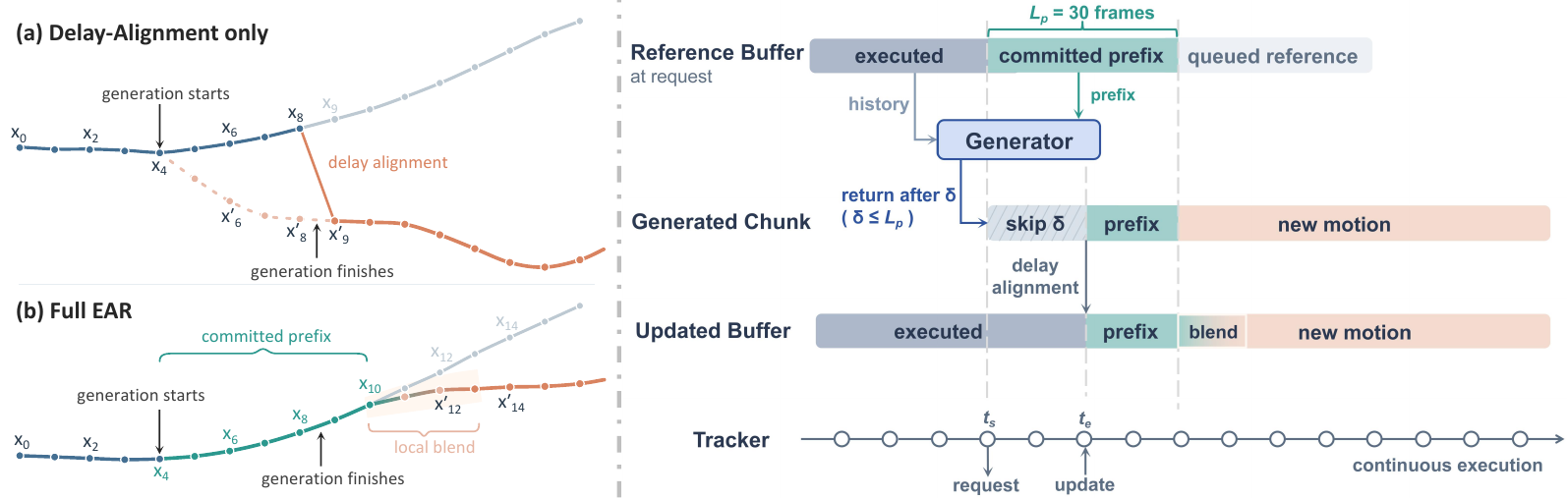}
\caption{\textbf{Illustration of Execution-Aligned Relay (EAR).} Left: Comparison of (a) delay alignment alone and (b) EAR with committed-prefix preservation and local blending. Right: Asynchronous motion generation and reference buffer updates, where EAR skips executed frames, preserves remaining committed references, and smoothly integrates newly generated motions for continuous humanoid execution.}
    \label{fig:ear}
\end{figure}

To enable continuous motion generation without interrupting robot execution, we introduce Execution-Aligned Relay (EAR), which coordinates asynchronous generation and tracking through a shared reference buffer $\mathbf{X}^{\mathrm{ref}}$. As shown in Fig.~\ref{fig:ear}, the generator asynchronously synthesizes future motion chunks, while the tracker continuously retrieves and executes buffered references. A new generation request is triggered whenever the remaining buffered horizon falls below a predefined threshold. Since the tracker continues advancing during generation, the newly synthesized motion should remain consistent with references already committed for execution and align with the updated execution timeline. EAR addresses these challenges through committed-reference-conditioned continuation, execution-aligned reference updates, and local blending.

\vspace{0.5\baselineskip}
\noindent
\textbf{Committed-Reference Conditioned Continuation.}
At the generation request time \(t_s\), a portion of the buffered future references has already been committed for execution and cannot be arbitrarily modified. To ensure consistency with the ongoing execution trajectory, EAR incorporates these committed references into the generative process. Specifically, we extract a committed motion prefix of length \(L_p\) from the reference buffer $\mathbf{X}_{\mathrm{old}}^{\mathrm{ref}}$:
\begin{equation}
    \mathbf{P} = \mathbf{X}_{\mathrm{old}}^{\mathrm{ref}}[t_s:t_s+L_p].
    \label{eq:committed_prefix}
\end{equation}
Given the motion history $\mathbf{H}$, multimodal condition $\mathbf{c}$, and committed prefix $\mathbf{P}$, the generator synthesizes a new motion chunk $\hat{\mathbf{X}}$ (Eq. \ref{eq:chunk_generation}) subject to the constraint $\hat{\mathbf{X}}_{0:L_p}=\mathbf{P}$. This constraint is strictly enforced by replacing the first $L_p$ frames of the generated chunk with the committed prefix, ensuring exact consistency with the existing reference buffer. While the motion history provides temporal context for continuation, the committed prefix explicitly constrains the future references that must remain unchanged. %By incorporating these references into motion synthesis, EAR enables newly generated motions to extend the existing execution trajectory, rather than generating independent chunks and reconciling their boundaries afterward.

\vspace{0.5\baselineskip}
\noindent
\textbf{Execution-Aligned Reference Update.}
Although committed-prefix conditioning preserves consistency with existing references, generation latency introduces a temporal mismatch between the synthesized motion and the advancing tracker. Let \(t_e\) denote the execution frame when generation completes, and \(\delta=t_e-t_s\) the number of control frames elapsed during generation. Since the generated chunk is indexed from the generation request time \(t_s\), directly inserting the entire chunk into the reference buffer would misalign the generated motion with the current execution timeline, as shown in Fig. \ref{fig:ear}(a).

To compensate for this delay, EAR performs an execution-aligned update under the scheduling condition $\delta \leq L_p$. Specifically, the first $\delta$ frames of the generated chunk correspond to elapsed execution time and are no longer required. The committed prefix $\mathbf{P}$ is preserved from the existing reference buffer, and the newly generated motions are integrated immediately after this prefix. The resulting reference trajectory is defined as
\begin{equation}
    \mathbf{X}^{\mathrm{ref}}[t] =
    \begin{cases}
        \mathbf{X}_{\mathrm{old}}^{\mathrm{ref}}[t],
        & t < t_e,\\
        \hat{\mathbf{X}}[t-t_s],
        & t_e \leq t < t_s+L,
    \end{cases}
    \label{eq:ear_reference_update}
\end{equation}
where $L$ denotes the generated chunk length. This update preserves unexecuted committed references while inserting newly generated motions at their corresponding positions on the execution timeline, compensating for generation latency without disrupting ongoing execution.

\vspace{0.5\baselineskip}
\noindent
\textbf{Local Blending.}
Although the aforementioned operations ensure consistency across the reference buffer, discontinuities may still arise near the boundary between committed and newly generated motions. To mitigate these artifacts, EAR applies local blending within a short transition window ($L_b$) following the committed prefix, smoothly integrating newly generated motions with existing uncommitted references. This procedure suppresses abrupt changes in root velocity and transition jerk during reference updates, thereby improving overall motion continuity. Further details are provided in the Supplementary Material.

\subsection{Continuation-Aware Motion Generation}
\label{sec:cag}

To support execution-constrained motion continuation, we introduce Continuation-Aware Generation (CAG), a training strategy designed to enable coherent long-horizon generation under committed-prefix constraints. We adopt a conditional flow-matching Transformer~\cite{Lipman2023FlowMatching,Peebles2023DiT} to generate motion chunks in the latent space of a pretrained Temporal VAE~\cite{Chen2023MLD}. The Transformer employs bidirectional self-attention to capture intra-chunk dependencies, while motion history and multimodal conditions provide contextual guidance for generation. To improve continuation coherence and robustness during autoregressive generation, CAG incorporates random prefix conditioning, cross-chunk training with predicted history, and motion-space regularization.

\vspace{0.5\baselineskip}
\noindent
\textbf{Random Prefix Conditioning.}
To enable the model to generate motion under committed-reference constraints, we introduce random prefix conditioning during training. Given a motion chunk \(\mathbf X\), we randomly sample a prefix length $L_p$ and treat the corresponding frames as known motion constraints. During latent flow matching, noisy prefix latents are replaced with their clean counterparts and excluded from the velocity-matching loss, allowing the model to generate the remaining motion conditioned on the known prefix. This strategy establishes a consistent conditioning mechanism between training and inference: randomly sampled prefixes during CAG training correspond to the committed motion references provided by EAR at inference time. Consequently, the model learns to continue existing motions while preserving the given prefix.

\vspace{0.5\baselineskip}
\noindent
\textbf{Cross-Chunk Training with Predicted History.}
To mitigate error accumulation caused by the discrepancy between ground-truth training histories and generated inference histories~\cite{Bengio2015ScheduledSampling,Huang2025SelfForcing}, we jointly train two temporally overlapping motion chunks, \(\mathbf X^{(1)}\) and \(\mathbf X^{(2)}\), sampled from the same sequence. Specifically, the history of the second chunk is constructed from either the predicted or ground-truth motion of the first chunk:
\begin{equation}
\mathbf H^{(2)} =
\begin{cases}
\operatorname{Hist}\left(
\operatorname{sg}(\hat{\mathbf X}^{(1)})
\right),
& \text{with probability } \rho,\\[6pt]
\operatorname{Hist}(\mathbf X^{(1)}),
& \text{with probability } 1-\rho,
\end{cases}
\label{eq:predicted_history}
\end{equation}
where $\operatorname{Hist}(\cdot)$ extracts motion history, $\rho$ controls the predicted-history probability, and $\operatorname{sg}(\cdot)$ denotes stop-gradient. To avoid the computational cost of multi-step flow sampling during training, we approximate the first-chunk prediction \(\hat{\mathbf X}^{(1)}\) using a single velocity-field evaluation at a randomly sampled flow timestep, followed by latent decoding. By exposing the second chunk to both ground-truth and imperfect generated histories, the model learns to maintain robust continuation under prediction errors, thereby improving long-horizon generation stability.

\vspace{0.5\baselineskip}
\noindent
\textbf{Transition Dynamics and Physical Consistency.}
We further introduce motion-space regularization to enforce transition smoothness and physical plausibility~\cite{Yuan2023PhysDiff}. Specifically, we penalize discrepancies in velocity, acceleration, and jerk against the ground truth within a localized transition window immediately following the prefix, ensuring smooth kinematic continuity. Additionally, we integrate history-derived grounding features alongside contact-aware objectives to suppress vertical drift, foot penetration, and foot sliding. Detailed formulations are provided in the supplementary material.

\subsection{Trajectory-Guided Distillation}
\label{sec:tgd}

The computational cost of multi-step flow integration may exceed the real-time execution budget of EAR. Directly reducing the number of integration steps lowers inference latency but often degrades generation quality~\cite{Salimans2022ProgressiveDistillation,Song2023ConsistencyModels}. To address this issue, we employ Trajectory-Guided Distillation (TGD), which distills a pretrained 50-step Euler teacher into a 4-step student for efficient conditional motion generation.

The student is initialized with the teacher's weights, while the teacher remains frozen throughout distillation. Both models share the same initial noise, motion history, multimodal conditions, and known prefix to ensure consistent generation settings. However, conventional endpoint-only supervision constrains only the final generated latent, leaving intermediate integration states unconstrained and potentially allowing the student to deviate from the teacher's conditional sampling trajectory. To provide more comprehensive supervision for few-step integration, TGD jointly matches the final generated latent and intermediate integration states:
\begin{equation}
\begin{aligned}
\mathcal L_{\mathrm{TGD}}
={}
\underbrace{
\left\|
\mathbf Z_1^{S}
-
\operatorname{sg}(\mathbf Z_1^{T})
\right\|_{\mathcal M}^{2}
}_{\text{Endpoint supervision}}+
\frac{\lambda_{\mathrm{traj}}}{|\mathcal T|}
\underbrace{
\sum_{\tau\in\mathcal T}
\left\|
\mathbf Z_{\tau}^{S}
-
\operatorname{sg}(\widetilde{\mathbf Z}_{\tau}^{T})
\right\|_{\mathcal M}^{2}
}_{\text{Trajectory supervision}}.
\end{aligned}
\end{equation}
Here, \(T\) and \(S\) denote the teacher and student, respectively, and \(\mathcal T\) contains the intermediate integration timesteps of the student. Since the two models use different integration schedules, $\widetilde{\mathbf Z}_{\tau}^{T}$ is obtained by linearly interpolating the teacher's sampling trajectory at the corresponding student timestep $\tau$. The masked norm \(\|\cdot\|_{\mathcal M}^{2}\) excludes padded frames and known prefixes from supervision. 
The endpoint term preserves the teacher's final generation result, while the trajectory term guides the student's intermediate states toward the teacher's sampling path. By combining these two forms of supervision, TGD improves the fidelity of few-step integration while substantially reducing inference cost, enabling efficient motion generation within the real-time execution budget of EAR.

%%%%%%%%% EXPERIMENTS
\section{Experiments}
We evaluate MotionRelay in simulation and on a real humanoid robot to investigate two questions: (1) Can MotionRelay coordinate asynchronous motion generation and tracking to maintain smooth and stable humanoid execution? (2)  Can MotionRelay sustain high-quality motion generation over long horizons while meeting real-time inference requirements?
The supplementary material provides detailed metric definitions and additional information on training configurations, computational hardware, deployment details and video demonstrations on a real humanoid robot.

\vspace{0.5\baselineskip}
\noindent
\textbf{Datasets.}
We use HumanML3D~\cite{Guo_2022_CVPR} for text-conditioned generation and FineDance~\cite{li2023finedance} for music-conditioned generation. The datasets contain 26,846 and 203 source sequences, respectively.
We segment FineDance into non-overlapping 60-second clips and retain the shorter final segments, yielding 565 clips. To train the generator to produce robot reference motions directly, we retarget the human motions to the robot using GMR~\cite{araujo2026gmr}. 
To mitigate artifacts such as foot penetration and floating, we track the retargeted motions in simulation with a privileged PPO policy~\cite{liu2026heft} and record the resulting robot trajectories.
After filtering, the processed datasets contain 24,846 text–motion sequences (19,842/1,238/3,766 for training, validation, and testing) and 534 music–motion sequences (466/15/53), with mean durations of 7.46 s and 48.77 s, respectively.

\vspace{0.5\baselineskip}
\noindent
\textbf{Evaluation Metrics.}
We evaluate MotionRelay along four dimensions.
\textbf{1) Motion generation quality.} For text-conditioned generation~\cite{Petrovich2023TMR}, we report Fréchet Inception Distance (FID), Matching Score (Match), and Top-3 R-Precision (R@3). For music-conditioned generation~\cite{Li2021AIST}, we report FID computed on  kinetic and geometric features (FID-K/G) and Beat Alignment (BeatAlign).
 \textbf{2) Physical executability.} We assess contact quality, physical plausibility, and tracking accuracy using Contact Sliding Speed (C-Slide), Foot-Ground Error (Ground), Body Jerk (Body Jerk), Physical Foot Contact Score (PFC)~\cite{Tseng_2023_CVPR}, Mean Per-Joint Position Error (MPJPE), acceleration error (\(E_{\mathrm{acc}}\)), and fall rate (Fall$^*$).
\textbf{3) Execution continuity.} We measure root velocity discontinuity (Root \(\Delta v\)) and transition jerk (Trans. Jerk) at reference-update boundaries. 
\textbf{4) Inference efficiency.} We  report generation latency (Lat.) to assess computational cost and real-time feasibility. 
% Detailed metric definitions are provided in the Supplementary Material.

\vspace{0.5\baselineskip}
\noindent
\textbf{Implementation Details.}
All experiments use a control frequency of 50 Hz. The generator predicts $L=250$ frames given $L_h=250$ history frames. During CAG training, consecutive chunks overlap by 50 frames.
We train the motion VAE for 15,000 steps, followed by 305,000 steps of flow-matching teacher training. Both stages use AdamW with linear warmup and cosine learning-rate decay, and a global batch size of 384. The initial learning rates are \(10^{-4}\) for the VAE and \(3\times10^{-5}\) for the teacher. For TGD, we distill the teacher, which uses a 50-step Euler sampler, into a 4-step student over 5,000 training steps with a batch size of 64 and a learning rate of \(10^{-6}\). For EAR, we set the committed prefix length to \(L_p=30\) frames and the local blending window to \(L_b=12\) frames. 

\subsection{Continuous Humanoid Execution}
\label{sec:continuous_execution}

%\vspace{0.5\baselineskip}
%\noindent
\textbf{Asynchronous Execution Performance.}
% Table 1: Continuous execution and EAR component analysis
\begin{table*}[t]
\centering
\caption{\textbf{Continuous execution and EAR component analysis,}
comparing offline execution with asynchronous variants under text- and music-conditioned settings.}
\label{tab:async_execution}

\begingroup
\scriptsize
\renewcommand{\arraystretch}{1.16}
\setlength{\tabcolsep}{3pt}

\begin{minipage}[t]{0.495\textwidth}
\centering
\textbf{(a) Text-conditioned}\\[4pt]
\resizebox{\linewidth}{!}{%
\begin{tabular}{@{}lccc rrrrrr@{}}
\toprule
& \multicolumn{3}{c}{Components}
& \multicolumn{4}{c}{Quality \& Tracking}
& \multicolumn{2}{c}{Continuity} \\
\cmidrule(lr){2-4}
\cmidrule(lr){5-8}
\cmidrule(l){9-10}
Configuration
& D & P & B
& R@3$\uparrow$
& C-Slide$\downarrow$
& MPJPE$\downarrow$
& $E_{\mathrm{acc}}\downarrow$
& Root $\Delta v\downarrow$
& Trans. Jerk$\downarrow$ \\
\midrule
Offline Oracle
& -- & -- & --
& 74.91 & 0.335 & 29.34 & 2.225
& -- & -- \\
\midrule
Naive Async
& -- & -- & --
& 73.55 & 0.357 & 30.60 & 2.654
& 1.807 & 49.64 \\
Delay-Aligned
& $\checkmark$ & -- & --
& 73.18 & 0.357 & 30.63 & 2.627
& 1.894 & 51.71 \\
Delay + Prefix
& $\checkmark$ & $\checkmark$ & --
& 74.64 & 0.340 & \textbf{29.82} & 2.549
& 2.438 & 26.49 \\
Delay + Blend
& $\checkmark$ & -- & $\checkmark$
& 74.35 & 0.351 & 30.45 & 2.270
& 0.108 & 1.81 \\
\textbf{Full EAR}
& $\checkmark$ & $\checkmark$ & $\checkmark$
& \textbf{74.83} & \textbf{0.335} & 29.83 & \textbf{2.233}
& \textbf{0.107} & \textbf{1.52} \\
\bottomrule
\end{tabular}%
}
\end{minipage}%
\hfill
\begin{minipage}[t]{0.495\textwidth}
\centering
\textbf{(b) Music-conditioned}\\[4pt]
\resizebox{\linewidth}{!}{%
\begin{tabular}{@{}lccc rrrrrr@{}}
\toprule
& \multicolumn{3}{c}{Components}
& \multicolumn{4}{c}{Quality \& Tracking}
& \multicolumn{2}{c}{Continuity} \\
\cmidrule(lr){2-4}
\cmidrule(lr){5-8}
\cmidrule(l){9-10}
Configuration
& D & P & B
& BeatAlign$\uparrow$
& PFC$\downarrow$
& MPJPE$\downarrow$
& $E_{\mathrm{acc}}\downarrow$
& Root $\Delta v\downarrow$
& Trans. Jerk$\downarrow$ \\
\midrule
Offline Oracle
& -- & -- & --
& 0.4257 & 0.0634 & 99.54 & 3.517
& -- & -- \\
\midrule
Naive Async
& -- & -- & --
& 0.4251 & 0.2084 & 89.75 & 4.770
& 2.173 & 90.72 \\
Delay-Aligned
& $\checkmark$ & -- & --
& 0.4232 & 0.2677 & 97.59 & 4.696
& 2.525 & 101.13 \\
Delay + Prefix
& $\checkmark$ & $\checkmark$ & --
& \textbf{0.4277} & 0.1343 & \textbf{82.55} & 4.055
& 2.679 & 42.03 \\
Delay + Blend
& $\checkmark$ & -- & $\checkmark$
& 0.4247 & 0.0824 & 106.99 & 3.688
& \textbf{0.140} & 3.59 \\
\textbf{Full EAR}
& $\checkmark$ & $\checkmark$ & $\checkmark$
& 0.4256 & \textbf{0.0634} & 89.70 & \textbf{3.503}
& 0.159 & \textbf{3.23} \\
\bottomrule
\end{tabular}%
}
\end{minipage}

\par\vspace{3pt}
{\scriptsize\raggedright
\emph{Notes.} D: delay alignment; P: committed-prefix conditioning; B: local blending.
R@3 is reported in \%, C-Slide and Root $\Delta v$ in m/s, MPJPE in mm,
$E_{\mathrm{acc}}$ in mm/frame$^2$, and Trans. Jerk in $10^3$ rad/s$^3$.
Bold indicates the best online result for each metric.\par}
\endgroup
\end{table*}
We evaluate EAR by comparing Full EAR with an Offline Oracle and four asynchronous variants (Naive Async, Delay-Aligned Async, Delay + Prefix, and Delay + Blend). All configurations use the same 4-step student generator and MimicLite tracking policy~\cite{mimiclite2026}.

As shown in Tab.~\ref{tab:async_execution}, delay alignment alone yields limited gains in execution continuity. Committed-prefix conditioning improves motion quality and tracking accuracy, with discontinuities still evident at reference-update boundaries. Local blending reduces both \textit{Root $\Delta v$} and \textit{Transition Jerk}, though tracking accuracy can degrade under either text or music conditioning.
Full EAR combines delay alignment, committed-prefix conditioning, and local blending. Relative to Delay-Aligned Async, it reduces Root $\Delta v$ from 1.894 to 0.107 and Transition Jerk from 51.71 to 1.52 under text conditioning. Under music conditioning, the corresponding values decrease from 2.525 to 0.159 and from 101.13 to 3.23. Full EAR also achieves overall performance close to the Offline Oracle. The ablations highlight the complementary roles of committed-prefix conditioning in improving motion quality and tracking, and local blending in smoothing reference updates.

\vspace{0.5\baselineskip}
\noindent
\textbf{Real-World Deployment.}
\begin{figure}[t]
    \centering
    \includegraphics[width=\columnwidth]{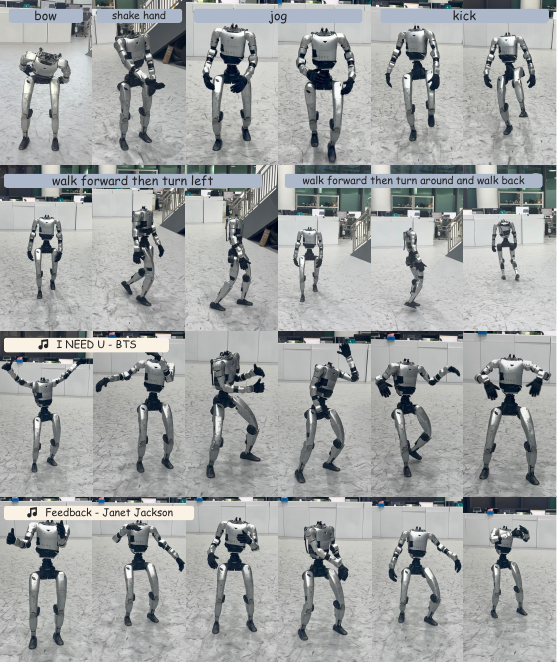}
    \caption{\textbf{Real-world deployment on Unitree G1.}
    Top: Diverse text-conditioned behaviors and multi-stage locomotion commands.
    Bottom: Continuous music-conditioned motions driven by two one-minute audio clips.}
    \label{fig:real_world1.0}
\end{figure}
We deploy MotionRelay on a Unitree G1 humanoid robot, with the motion generator running on an external computer and the tracking policy running onboard.  Fig.~\ref{fig:real_world1.0} shows real-world execution under both text and music conditioning. 
For text-conditioned generation (top), the robot performs individual actions such as bowing, shaking hands, jogging, and kicking, as well as extended locomotion sequences that combine walking and turning.
For music-conditioned generation (bottom), we use two one-minute audio clips, \textit{I NEED U by BTS} and \textit{Feedback by Janet Jackson}. In both trials, the robot performs continuous full-body motion in response to the music. During text- and music-conditioned execution, the generator produces new motion chunks asynchronously, and the system incorporates them into the reference buffer while the robot tracks the current reference. This allows execution to continue across reference updates. The supplementary material provides additional deployment details and video demonstrations.

% For text-conditioned demonstrations include diverse behaviors such as bowing, handshaking, and kicking, as well as multi-stage locomotion involving walking and turning. The system also supports online instruction switching without interrupting execution. For music-conditioned generation, the robot performs continuous full-body motions driven by multiple one-minute audio clips. Across both modalities, MotionRelay updates future motion references while the robot continues tracking, enabling smooth transitions between successive motion chunks. Additional deployment details and demonstrations are provided in the Supplementary Material.

\subsection{Motion Generation Quality and Efficiency}

\textbf{Multimodal Motion Quality and Trackability.}
% Table 2: Multimodal motion generation and tracking
\begin{table*}[t]
\centering
\caption{\textbf{Multimodal motion generation and tracking.}
Comparison of text- and music-conditioned motion generation quality and physical trackability on the Unitree G1.}
\label{tab:multimodal_results}

\begingroup
\scriptsize
\setlength{\tabcolsep}{2pt}
\renewcommand{\arraystretch}{1.10}

\begin{minipage}[t]{0.495\textwidth}
\centering
\textbf{(a) Text-conditioned}\\[4pt]
\resizebox{\linewidth}{!}{%
\begin{tabular}{@{}lrrrrrrr@{}}
\toprule
Method
& FID$\downarrow$
& Match$\downarrow$
& R@3$\uparrow$
& C-Slide$\downarrow$
& Ground$\downarrow$
& MPJPE$\downarrow$
& Fall$^*\downarrow$ \\
\midrule
GENMO~\cite{Li_2025_ICCV} + GMR
& 61.35 & 1.27 & 48.54 & \textbf{0.246}
& 3.34 & 39.91 & 4.83 \\
TextOp~\cite{Xie2026TextOp}
& 44.05 & 1.27 & 37.87 & 0.447
& 2.51 & 29.39 & 3.51 \\
Kimodo~\cite{rempe2026kimodo}
& 28.46 & 1.24 & 52.87 & 0.405
& \textbf{1.36} & \textbf{27.81} & 4.28 \\
OMG-DiT~\cite{Huang2026OMG}
& 76.51 & 1.35 & 26.90 & 0.664
& 5.29 & 126.83 & 32.66 \\
\midrule
\textbf{Ours (Student-4)}
& \textbf{4.61} & \textbf{1.10}
& \textbf{74.83} & 0.335
& 1.68 & 29.30 & \textbf{3.24} \\
\bottomrule
\end{tabular}%
}
\end{minipage}%
\hfill
\begin{minipage}[t]{0.495\textwidth}
\centering
\textbf{(b) Music-conditioned}\\[4pt]
\resizebox{\linewidth}{!}{%
\begin{tabular}{@{}lrrrrrrr@{}}
\toprule
Method
& FID-K$\downarrow$
& FID-G$\downarrow$
& BeatAlign$\uparrow$
& PFC$\downarrow$
& Ground$\downarrow$
& MPJPE$\downarrow$
& Fall$^*\downarrow$ \\
\midrule
GENMO~\cite{Li_2025_ICCV} + GMR
& 92.45 & 4.30 & 0.4016
& \textbf{0.0429} & 8.04 & 146.92 & 35.85 \\
LODGE~\cite{Li_2024_CVPR} + GMR
& 91.04 & \textbf{1.55} & 0.3960
& 0.0473 & \textbf{2.45} & 156.87 & 52.83 \\
Bailando~\cite{Siyao_2022_CVPR} + GMR
& 180.75 & 7.33 & 0.3879
& 0.2571 & 17.34 & 219.53 & 60.38 \\
OMG-DiT~\cite{Huang2026OMG}
& 181.86 & 5.20 & 0.3709
& 0.1272 & 18.82 & 222.79 & 79.25 \\
\midrule
\textbf{Ours (Student-4)}
& \textbf{40.05} & 2.68 & \textbf{0.4257}
& 0.0634 & 3.48 & \textbf{104.22}
& \textbf{26.42} \\
\bottomrule
\end{tabular}%
}
\end{minipage}

\par\vspace{3pt}
{\scriptsize\raggedright
\emph{Notes.} Human-motion baselines marked ``+ GMR'' are retargeted to the Unitree G1.
Text FID is scaled by $10^2$;
R@3 and Fall$^*$ are reported in \%, Ground in cm, C-Slide in m/s, and MPJPE in mm.
Bold indicates the best result.\par}
\endgroup
\end{table*}
We compare MotionRelay with representative text- and music-conditioned motion generation methods.  We evaluate all methods in a common Unitree G1 motion representation and use the same MimicLite tracking policy. As shown in Tab.~\ref{tab:multimodal_results}, 
MotionRelay achieves the best FID, Matching Score, and R@3 under text conditioning, and the best FID-K and Beat Alignment under music conditioning. It also records the lowest fall rate in both modalities, achieves the best tracking accuracy for music-conditioned motions, and remains competitive for text-conditioned motions. Individual baselines perform better on some contact and grounding metrics.

\vspace{0.5\baselineskip}
\noindent
\textbf{Long-Horizon Motion Stability.}
\label{sec:long_horizon}
\begin{figure}[t]
    \centering
    \includegraphics[width=\columnwidth]{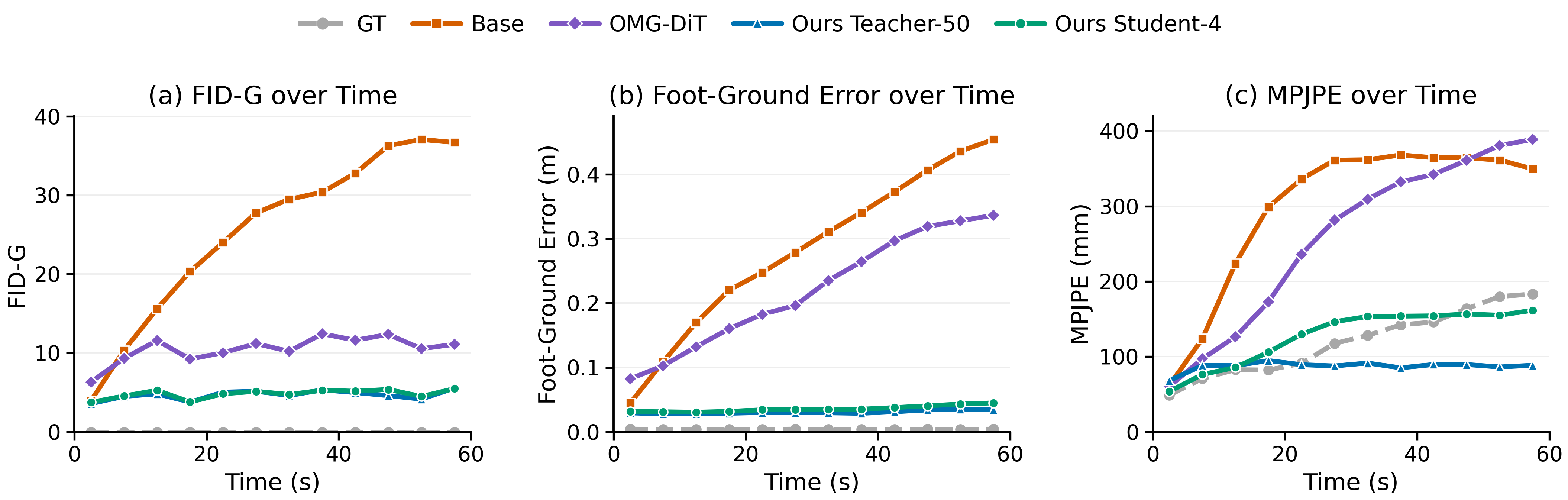}
    \caption{\textbf{Long-horizon motion stability.}
    Temporal evaluation of (a) FID-G, (b) Foot-Ground Error, and (c) tracking MPJPE on 60-second music-conditioned motion sequences. Results are evaluated on 28 FineDance test sequences using non-overlapping 5-second windows.}
    \label{fig:long_horizon}
\end{figure}
We generate 60-second music-conditioned motions for 28 FineDance test sequences and evaluate FID-G, Foot-Ground Error, and tracking MPJPE in non-overlapping 5-second windows. The comparison includes Teacher-50, Student-4, OMG-DiT~\cite{Huang2026OMG}, and a MotionRelay variant without CAG (Base).
As shown in Fig.~\ref{fig:long_horizon}, all three metrics increase over time for Base. 
OMG-DiT maintains stable FID-G, while its Foot-Ground Error and tracking MPJPE increase. Teacher-50 and Student-4 maintain low FID-G and Foot-Ground Error throughout the sequences. Teacher-50 also maintains nearly constant tracking MPJPE. Student-4 shows a moderate initial increase in MPJPE before stabilizing below both baselines. The comparison with Base shows that CAG mitigates error accumulation over time, and Student-4 retains much of the teacher’s long-horizon stability with four steps.

% Table 3: Few-step motion generation
\begin{table}[t]
\centering
\caption{\textbf{Few-step motion generation.}
 Comparison of generation quality and inference efficiency across different sampling and distillation strategies under text and music conditioning.}
\label{tab:few_step_efficiency}

\begingroup
\scriptsize
\setlength{\tabcolsep}{3pt}
\renewcommand{\arraystretch}{1.10}

\textbf{(a) Text-conditioned}\par\vspace{4pt}
\begin{tabular*}{\columnwidth}{@{}l@{\extracolsep{\fill}}rrrr@{}}
\toprule
Method & R@3$\uparrow$ & FID$\downarrow$
& MPJPE$\downarrow$ & Lat.$\downarrow$ \\
\midrule
Teacher-50 & 73.87 & \textbf{4.37} & 30.04 & 0.8276 \\
Teacher-4 & 70.66 & 12.40 & 28.00 & 0.1177 \\
Endpoint-only-4 & 65.93 & 4.66 & \textbf{26.94} & \textbf{0.1109} \\
\textbf{Ours (Student-4)} & \textbf{74.83} & 4.61 & 29.30 & 0.1170 \\
\bottomrule
\end{tabular*}

\vspace{7pt}

\textbf{(b) Music-conditioned}\par\vspace{4pt}
\begin{tabular*}{\columnwidth}{@{}l@{\extracolsep{\fill}}rrrrr@{}}
\toprule
Method & FID-K$\downarrow$ & FID-G$\downarrow$
& BeatAlign$\uparrow$ & MPJPE$\downarrow$ & Lat.$\downarrow$ \\
\midrule
Teacher-50 & 40.22 & 2.37 & 0.4274 & 74.05 & 2.4365 \\
Teacher-4 & 282.19 & 10.08 & \textbf{0.4275}
& \textbf{36.51} & 0.1808 \\
Endpoint-only-4 & 46.73 & \textbf{2.29} & 0.4070
& 106.19 & \textbf{0.1740} \\
\textbf{Ours (Student-4)} & \textbf{40.05} & 2.68 & 0.4257
& 104.22 & 0.1913 \\
\bottomrule
\end{tabular*}

\par\vspace{3pt}
{\scriptsize\raggedright
\emph{Notes.} Text FID values are scaled by $10^2$; R@3 is reported in \%, MPJPE in mm, and latency (Lat.) in seconds. Boldface indicates the best result.\par}
\endgroup
\end{table}

\vspace{0.5\baselineskip}
\noindent
\textbf{Efficient Motion Generation.}
We evaluate TGD using four configurations. Teacher-50 is the pretrained teacher sampled with 50 Euler steps. Teacher-4 samples the same teacher in four steps. Endpoint-only-4 is a four-step student distilled with endpoint supervision alone. Student-4 uses TGD with both endpoint and intermediate trajectory supervision.
As shown in Tab.~\ref{tab:few_step_efficiency}, reducing the teacher’s sampler to four steps substantially degrades generation quality, especially under music conditioning. Endpoint-only distillation partially recovers this loss, and TGD more closely preserves Teacher-50’s generation quality and condition alignment across both modalities. Relative to Teacher-50, Student-4 reduces generation latency from 0.8276 s to 0.1170 s for text and from 2.4365 s to 0.1913 s for music, yielding speedups of 7.1× and 12.7×. Both Student-4 latencies fall within EAR’s 0.6 s committed-prefix window, allowing generation to complete before the committed prefix is exhausted.

\subsection{Ablation Studies}
\noindent
\textbf{Execution-Aligned Relay.}
% We ablate EAR to examine the contributions of its individual components. The component ablations in Tab.~\ref{tab:async_execution} show that committed-prefix conditioning and local blending serve complementary roles during asynchronous execution. Committed-prefix conditioning improves tracking accuracy, while local blending reduces root velocity discontinuities and transition jerk at reference updates. Full EAR combines these benefits.
We ablate EAR to assess the contribution of each component during asynchronous execution. As shown in Tab.~\ref{tab:async_execution}, committed-prefix conditioning improves tracking accuracy by anchoring new references to motion already committed for execution, while local blending reduces root velocity discontinuities and transition jerk by gradually merging successive references at each update. Full EAR combines these benefits and achieves the best overall performance among the evaluated variants.

% Table 4: Continuation-Aware Generation ablation
\begin{table}[t]
\centering
\caption{\textbf{Ablation study of Continuation-Aware Generation (CAG).}
Evaluation on 28 music-conditioned sequences, each lasting 60 seconds.}
\label{tab:longhorizon_ablation}

\begingroup
\scriptsize
\setlength{\tabcolsep}{3pt}
\renewcommand{\arraystretch}{1.10}

\resizebox{\columnwidth}{!}{%
\begin{tabular}{@{}lrrrrr@{}}
\toprule
Configuration
& FID-G$\downarrow$
& Ground$\downarrow$
& Body Jerk$\downarrow$
& MPJPE$\downarrow$
& Fall$^*\downarrow$ \\
\midrule
\textbf{Full Model}
& 2.7381 & \textbf{0.0305}
& \textbf{380.41} & \textbf{87.20}
& \textbf{4/28} \\
w/o Random Prefix
& 13.3939 & 0.1436
& 2045.19 & 303.49 & 28/28 \\
w/o Cross-Chunk \& Pred. History
& \textbf{2.4496} & 0.0374
& 444.02 & 123.28 & 7/28 \\
w/o Transition \& Physical
& 2.5653 & 0.0578
& 395.64 & 95.01 & 5/28 \\
\bottomrule
\end{tabular}%
}

\par\vspace{3pt}
{\scriptsize\raggedright
\emph{Notes.} Ground is in m, Body Jerk in m/s$^3$, MPJPE in mm,
and Fall$^*$ reports counts out of 28. Bold indicates the best result.\par}
\endgroup
\end{table}
\vspace{0.5\baselineskip}
\noindent
\textbf{Continuation-Aware Generation.}
We ablate each CAG training component to assess its contribution to long-horizon generation.  As shown in Tab.~\ref{tab:longhorizon_ablation}, removing random prefix conditioning increases the number of sequences with falls from 4 to all 28. Removing cross-chunk training with predicted history slightly improves FID-G but increases Foot-Ground Error, body jerk, and tracking MPJPE, with falls rising from 4 to 7 sequences. Removing the transition-dynamics and physical-consistency regularizers increases Foot-Ground Error from 0.0305 to 0.0578 m and also increases body jerk, tracking MPJPE, and the number of sequences with falls. 
These results demonstrate that random prefix conditioning, predicted-history training, and physical-consistency regularization play complementary roles in ensuring coherent, physically plausible, and stable long-horizon motion generation. 

%%%%%%%%% CONCLUSION

\section{Conclusion}
\label{sec:conclusion}

We presented MotionRelay, a  framework that integrates real-time text- and music-conditioned motion generation with continuous humanoid execution. In MotionRelay, Execution-Aligned Relay coordinates asynchronous generation and tracking to smooth transitions at reference updates. Continuation-Aware Generation mitigates error accumulation over long horizons, and Trajectory-Guided Distillation reduces inference latency while preserving the teacher’s generation quality. Simulation experiments demonstrate that MotionRelay produces high-quality, trackable motions under both text and music conditioning. On a physical Unitree G1, we successfully demonstrate the continuous execution of text-conditioned action sequences and one-minute music-conditioned motions.  

\noindent
\textbf{Limitations.}
Our hardware evaluation is limited to the Unitree G1. Differences in joint configurations and actuation limits across humanoid platforms may require adapting motion retargeting and low-level tracking, and further hardware experiments are needed to establish whether MotionRelay maintains tracking accuracy  on other platforms.

%%%%%%%%% LLM USAGE STATEMENT
% Mandatory for CVPR 2027.
% Must appear after the main text and before references.
% Excluded from the 8-page main paper limit.
\section*{LLM Usage Statement}
OpenAI's ChatGPT and Codex were used as assistive tools in this research. ChatGPT assisted with manuscript organization, academic writing and language refinement, literature review, discussions of experimental results, and the design of schematic illustrations. Codex assisted with the implementation and debugging of model training and inference code, as well as data processing, experimental evaluation, and visualization scripts. All AI-assisted content, including code and manuscript materials, was reviewed, validated, and revised as necessary by the authors. The authors take full responsibility for the research methodology, experimental results, interpretations, and final manuscript.

%%%%%%%%% REFERENCES
{
    \small
    \bibliographystyle{ieeenat_fullname}
    \bibliography{main}

@String(CVPR   = {CVPR})

@String(ICCV   = {ICCV})

@String(ECCV   = {ECCV})

@String(ICLR   = {ICLR})

@String(AAAI   = {AAAI})

@inproceedings{Luo2023PHC,
  title     = {Perpetual Humanoid Control for Real-time Simulated Avatars},
  author    = {Luo, Zhengyi and Cao, Jinkun and Winkler, Alexander and Kitani, Kris and Xu, Weipeng},
  booktitle = {Proceedings of the IEEE/CVF International Conference on Computer Vision (ICCV)},
  pages     = {10895--10904},
  year      = {2023}
}

@article{He2024OmniH2O,
  title   = {{OmniH2O}: Universal and Dexterous Human-to-Humanoid Whole-Body Teleoperation and Learning},
  author  = {He, Tairan and Luo, Zhengyi and He, Xialin and Xiao, Wenli and Zhang, Chong and Zhang, Weinan and Kitani, Kris and Liu, Changliu and Shi, Guanya},
  journal = {arXiv preprint arXiv:2406.08858},
  year    = {2024},
  url     = {https://arxiv.org/abs/2406.08858}
}

@article{Luo2026SONIC,
  title   = {{SONIC}: Supersizing Motion Tracking for Natural Humanoid Whole-Body Control},
  author  = {Luo, Zhengyi and Yuan, Ye and Wang, Tingwu and Li, Chenran and {Casta\~neda}, Fernando and Chen, Sirui and Cao, Zi-Ang and Li, Jiefeng and Minor, David and Ben, Qingwei and Park, Jinhyung and Sami, David and Wang, Zi and Da, Xingye and Ding, Runyu and Hogg, Cyrus and Song, Lina and Lim, Edy and Jeong, Eugene and He, Tairan and Xue, Haoru and Xiao, Wenli and Yuen, Simon and Kautz, Jan and Chang, Yan and Iqbal, Umar and Fan, Linxi Jim and Zhu, Yuke},
  journal = {Science Robotics},
  volume  = {11},
  number  = {117},
  pages   = {eaed4592},
  year    = {2026},
  doi     = {10.1126/scirobotics.aed4592},
  url     = {https://doi.org/10.1126/scirobotics.aed4592}
}

@inproceedings{Serifi2024RobotMDM,
  title     = {Robot Motion Diffusion Model: Motion Generation for Robotic Characters},
  author    = {Serifi, Agon and Grandia, Ruben and Knoop, Espen and Gross, Markus and {B\"acher}, Moritz},
  booktitle = {SIGGRAPH Asia 2024 Conference Papers},
  pages     = {1--9},
  year      = {2024},
  publisher = {ACM},
  doi       = {10.1145/3680528.3687626},
  url       = {https://doi.org/10.1145/3680528.3687626}
}

@inproceedings{Yue2026RLPF,
  title     = {{RL} from Physical Feedback: Aligning Large Motion Models with Humanoid Control},
  author    = {Yue, Junpeng and Wang, Zepeng and Wang, Yuxuan and Zhang, Yu and Xu, Xinrun and Cao, Bin and Ding, Ziluo and Zheng, Sipeng and Wang, Jiangxing and Lu, Zongqing},
  booktitle = {Computer Vision -- ECCV 2026},
  pages     = {638--655},
  year      = {2026},
  publisher = {Springer}
}

@article{Huang2026OMG,
  title   = {{OMG}: Omni-Modal Motion Generation for Generalist Humanoid Control},
  author  = {Huang, Siqiao and Lee, Kun-Ying and Qiao, Dongming and He, Guanqi and Wang, Zhenyu and Li, Yitang and Zhu, Shaoting and Zhao, Hang},
  journal = {arXiv preprint arXiv:2606.10340},
  year    = {2026},
  url     = {https://arxiv.org/abs/2606.10340}
}

@article{Xie2026TextOp,
  title   = {{TextOp}: Real-time Interactive Text-Driven Humanoid Robot Motion Generation and Control},
  author  = {Xie, Weiji and Zheng, Jiakun and Han, Jinrui and Shi, Jiyuan and Zhang, Weinan and Bai, Chenjia and Li, Xuelong},
  journal = {arXiv preprint arXiv:2602.07439},
  year    = {2026},
  url     = {https://arxiv.org/abs/2602.07439}
}

@article{Jiang2025UniAct,
  title   = {{UniAct}: Unified Motion Generation and Action Streaming for Humanoid Robots},
  author  = {Jiang, Nan and He, Zimo and Yu, Wanhe and Pang, Lexi and Li, Yunhao and Li, Hongjie and Cui, Jieming and Li, Yuhan and Wang, Yizhou and Zhu, Yixin and Huang, Siyuan},
  journal = {arXiv preprint arXiv:2512.24321},
  year    = {2025},
  url     = {https://arxiv.org/abs/2512.24321}
}

@article{Chen2026ReactiveBFM,
  title   = {{ReactiveBFM}: Reactive Closed-Loop Motion Planning Towards Universal Humanoid Whole-Body Control},
  author  = {Chen, Xiao and Zeng, Weishuai and Niu, Xiaojie and Wang, Zirui and Li, Jianan and Wang, Huayi and Xu, Furui and Chen, Jiahe and Zhong, Weixiang and Ding, Lihe and Li, Kailin and Pang, Jiangmiao and Wang, Tai and Xue, Tianfan and Wang, Jingbo},
  journal = {arXiv preprint arXiv:2606.30362},
  year    = {2026},
  url     = {https://arxiv.org/abs/2606.30362}
}

@inproceedings{Zhang_2023_CVPR,
  title     = {Generating Human Motion From Textual Descriptions With Discrete Representations},
  author    = {Zhang, Jianrong and Zhang, Yangsong and Cun, Xiaodong and Zhang, Yong and Zhao, Hongwei and Lu, Hongtao and Shen, Xi and Shan, Ying},
  booktitle = {Proceedings of the IEEE/CVF Conference on Computer Vision and Pattern Recognition (CVPR)},
  pages     = {14730--14740},
  year      = {2023}
}

@inproceedings{Siyao_2022_CVPR,
  title     = {Bailando: {3D} Dance Generation by Actor-Critic {GPT} With Choreographic Memory},
  author    = {Siyao, Li and Yu, Weijiang and Gu, Tianpei and Lin, Chunze and Wang, Quan and Qian, Chen and Loy, Chen Change and Liu, Ziwei},
  booktitle = {Proceedings of the IEEE/CVF Conference on Computer Vision and Pattern Recognition (CVPR)},
  pages     = {11050--11059},
  year      = {2022}
}

@inproceedings{Yang2025UniMuMo,
  title     = {{UniMuMo}: Unified Text, Music, and Motion Generation},
  author    = {Yang, Han and Su, Kun and Zhang, Yutong and Chen, Jiaben and Qian, Kaizhi and Liu, Gaowen and Gan, Chuang},
  booktitle = {Proceedings of the AAAI Conference on Artificial Intelligence},
  volume    = {39},
  number    = {24},
  pages     = {25615--25623},
  year      = {2025},
  doi       = {10.1609/aaai.v39i24.34752},
  url       = {https://doi.org/10.1609/aaai.v39i24.34752}
}

@inproceedings{Tevet2023MDM,
  title     = {Human Motion Diffusion Model},
  author    = {Tevet, Guy and Raab, Sigal and Gordon, Brian and Shafir, Yonatan and Cohen-Or, Daniel and Bermano, Amit H.},
  booktitle = {International Conference on Learning Representations (ICLR)},
  year      = {2023},
  url       = {https://arxiv.org/abs/2209.14916}
}

@article{Zhang2024MotionDiffuse,
  title   = {{MotionDiffuse}: Text-Driven Human Motion Generation With Diffusion Model},
  author  = {Zhang, Mingyuan and Cai, Zhongang and Pan, Liang and Hong, Fangzhou and Guo, Xinying and Yang, Lei and Liu, Ziwei},
  journal = {IEEE Transactions on Pattern Analysis and Machine Intelligence},
  volume  = {46},
  number  = {6},
  pages   = {4115--4128},
  year    = {2024},
  doi     = {10.1109/TPAMI.2024.3355414},
  url     = {https://doi.org/10.1109/TPAMI.2024.3355414}
}

@inproceedings{Tseng_2023_CVPR,
  title     = {{EDGE}: Editable Dance Generation From Music},
  author    = {Tseng, Jonathan and Castellon, Rodrigo and Liu, Karen},
  booktitle = {Proceedings of the IEEE/CVF Conference on Computer Vision and Pattern Recognition (CVPR)},
  pages     = {448--458},
  year      = {2023}
}

@inproceedings{ijcai2024p120,
  title     = {{MCM}: Multi-condition Motion Synthesis Framework},
  author    = {Ling, Zeyu and Han, Bo and Wong, Yongkang and Lin, Han and Kankanhalli, Mohan and Geng, Weidong},
  booktitle = {Proceedings of the Thirty-Third International Joint Conference on Artificial Intelligence (IJCAI-24)},
  pages     = {1083--1091},
  year      = {2024},
  doi       = {10.24963/ijcai.2024/120},
  url       = {https://doi.org/10.24963/ijcai.2024/120}
}

@inproceedings{Lipman2023FlowMatching,
  author = {Lipman, Yaron and Chen, Ricky T. Q. and Ben-Hamu, Heli and Nickel, Maximilian and Le, Matthew},
  title = {Flow Matching for Generative Modeling},
  booktitle = {International Conference on Learning Representations (ICLR)},
  year = {2023},
  url = {https://openreview.net/forum?id=PqvMRDCJT9t}
}

@inproceedings{Zhao2025DartControl,
  title     = {{DartControl}: A Diffusion-Based Autoregressive Motion Model for Real-Time Text-Driven Motion Control},
  author    = {Zhao, Kaifeng and Li, Gen and Tang, Siyu},
  booktitle = {International Conference on Learning Representations (ICLR)},
  year      = {2025},
  url       = {https://arxiv.org/abs/2410.05260}
}

@inproceedings{Xiao2025MotionStreamer,
  title     = {{MotionStreamer}: Streaming Motion Generation via Diffusion-based Autoregressive Model in Causal Latent Space},
  author    = {Xiao, Lixing and Lu, Shunlin and Pi, Huaijin and Fan, Ke and Pan, Liang and Zhou, Yueer and Feng, Ziyong and Zhou, Xiaowei and Peng, Sida and Wang, Jingbo},
  booktitle = {Proceedings of the IEEE/CVF International Conference on Computer Vision (ICCV)},
  pages     = {10086--10096},
  year      = {2025}
}

@inproceedings{Shafir2024DoubleTake,
  title     = {Human Motion Diffusion as a Generative Prior},
  author    = {Shafir, Yonatan and Tevet, Guy and Kapon, Roy and Bermano, Amit H.},
  booktitle = {International Conference on Learning Representations (ICLR)},
  year      = {2024},
  url       = {https://arxiv.org/abs/2303.01418}
}

@inproceedings{Barquero_2024_CVPR,
  title     = {Seamless Human Motion Composition with Blended Positional Encodings},
  author    = {Barquero, German and Escalera, Sergio and Palmero, Cristina},
  booktitle = {Proceedings of the IEEE/CVF Conference on Computer Vision and Pattern Recognition (CVPR)},
  pages     = {457--469},
  year      = {2024}
}

@inproceedings{Li_2024_CVPR,
  title     = {{Lodge}: A Coarse to Fine Diffusion Network for Long Dance Generation Guided by the Characteristic Dance Primitives},
  author    = {Li, Ronghui and Zhang, Yuxiang and Zhang, Yachao and Zhang, Hongwen and Guo, Jie and Zhang, Yan and Liu, Yebin and Li, Xiu},
  booktitle = {Proceedings of the IEEE/CVF Conference on Computer Vision and Pattern Recognition (CVPR)},
  pages     = {1524--1534},
  year      = {2024}
}

@article{Raffel2020T5,
  author = {Raffel, Colin and Shazeer, Noam and Roberts, Adam and Lee, Katherine and Narang, Sharan and Matena, Michael and Zhou, Yanqi and Li, Wei and Liu, Peter J.},
  title = {Exploring the Limits of Transfer Learning with a Unified Text-to-Text Transformer},
  journal = {Journal of Machine Learning Research},
  volume = {21},
  number = {140},
  pages = {1--67},
  year = {2020},
  url = {https://www.jmlr.org/papers/v21/20-074.html}
}

@inproceedings{Perez2018FiLM,
  author = {Perez, Ethan and Strub, Florian and de Vries, Harm and Dumoulin, Vincent and Courville, Aaron C.},
  title = {{FiLM}: Visual Reasoning with a General Conditioning Layer},
  booktitle = {Proceedings of the AAAI Conference on Artificial Intelligence (AAAI)},
  volume = {32},
  pages = {3942--3951},
  year = {2018},
  doi = {10.1609/aaai.v32i1.11671}
}

@inproceedings{Salimans2022ProgressiveDistillation,
  author = {Salimans, Tim and Ho, Jonathan},
  title = {Progressive Distillation for Fast Sampling of Diffusion Models},
  booktitle = {International Conference on Learning Representations (ICLR)},
  year = {2022},
  url = {https://openreview.net/forum?id=TIdIXIpzhoI}
}

@inproceedings{Song2023ConsistencyModels,
  author = {Song, Yang and Dhariwal, Prafulla and Chen, Mark and Sutskever, Ilya},
  title = {Consistency Models},
  booktitle = {Proceedings of the 40th International Conference on Machine Learning (ICML)},
  series = {Proceedings of Machine Learning Research},
  volume = {202},
  pages = {32211--32252},
  year = {2023},
  publisher = {PMLR},
  url = {https://proceedings.mlr.press/v202/song23a.html}
}

@misc{mimiclite2026,
  author = {{RoboParty Lab Team}},
  title = {{MimicLite}: Efficient and Effective General Humanoid Motion Tracking},
  year = {2026},
  howpublished = {\url{https://github.com/EGalahad/mimic-lite}},
  note = {Technical report: \url{https://github.com/Roboparty/MimicLite/blob/main/mimic-lite.pdf}}
}

@inproceedings{Guo_2022_CVPR,
  title     = {Generating Diverse and Natural {3D} Human Motions From Text},
  author    = {Guo, Chuan and Zou, Shihao and Zuo, Xinxin and Wang, Sen and Ji, Wei and Li, Xingyu and Cheng, Li},
  booktitle = {Proceedings of the IEEE/CVF Conference on Computer Vision and Pattern Recognition (CVPR)},
  pages     = {5152--5161},
  year      = {2022}
}

@inproceedings{li2023finedance,
  title     = {{FineDance}: A Fine-grained Choreography Dataset for {3D} Full Body Dance Generation},
  author    = {Li, Ronghui and Zhao, Junfan and Zhang, Yachao and Su, Mingyang and Ren, Zeping and Zhang, Han and Tang, Yansong and Li, Xiu},
  booktitle = {Proceedings of the IEEE/CVF International Conference on Computer Vision (ICCV)},
  pages     = {10234--10243},
  year      = {2023}
}

@inproceedings{araujo2026gmr,
  title     = {Retargeting Matters: General Motion Retargeting for Humanoid Motion Tracking},
  author    = {Araujo, Joao Pedro and Ze, Yanjie and Xu, Pei and Wu, Jiajun and Liu, C. Karen},
  booktitle = {Proceedings of the IEEE International Conference on Robotics and Automation (ICRA)},
  year      = {2026},
  eprint    = {2510.02252},
  archivePrefix = {arXiv},
  url       = {https://arxiv.org/abs/2510.02252}
}

@inproceedings{Li_2025_ICCV,
  title     = {{GENMO}: A {GENeralist} Model for Human {MOtion}},
  author    = {Li, Jiefeng and Cao, Jinkun and Zhang, Haotian and Rempe, Davis and Kautz, Jan and Iqbal, Umar and Yuan, Ye},
  booktitle = {Proceedings of the IEEE/CVF International Conference on Computer Vision (ICCV)},
  pages     = {11766--11776},
  year      = {2025}
}

@article{rempe2026kimodo,
  title   = {{Kimodo}: Scaling Controllable Human Motion Generation},
  author  = {Rempe, Davis and Petrovich, Mathis and Yuan, Ye and Zhang, Haotian and Peng, Xue Bin and Jiang, Yifeng and Wang, Tingwu and Iqbal, Umar and Minor, David and de Ruyter, Michael and Li, Jiefeng and Tessler, Chen and Lim, Edy and Jeong, Eugene and Wu, Sam and Hassani, Ehsan and Huang, Michael and Yu, Jin-Bey and Chung, Chaeyeon and Song, Lina and Dionne, Olivier and Kautz, Jan and Yuen, Simon and Fidler, Sanja},
  journal = {arXiv preprint arXiv:2603.15546},
  year    = {2026},
  url     = {https://arxiv.org/abs/2603.15546}
}

@misc{Li2026TriangularResampling,
  title={Triangular Resampling for Long-Horizon Motion Generation},
  author={Kunhang Li and Yiyi Cai and Xiangyue Zhang and Fangyuan Tu and Yuhan Wu and Zhixiang Wang and Kaipeng Zhang and Haiyang Liu},
  year={2026},
  eprint={2609.34697},
  archivePrefix={arXiv},
  primaryClass={cs.CV},
  url={https://arxiv.org/abs/2609.34697}
}

@inproceedings{Black2025RTC,
  title={Real-Time Execution of Action Chunking Flow Policies},
  author={Black, Kevin and Galliker, Manuel Y. and Levine, Sergey},
  booktitle={Advances in Neural Information Processing Systems},
  year={2025}
}

@article{Black2025Training,
  title={Training-Time Action Conditioning for Efficient Real-Time Chunking},
  author={Black, Kevin and Ren, Allen Z. and Equi, Michael and Levine, Sergey},
  journal={arXiv preprint arXiv:2512.05964},
  year={2025}
}

@inproceedings{Liu2026Native,
  title={Learning Native Continuation for Action Chunking Flow Policies},
  author={Liu, Yufeng and Yu, Hang and Zhao, Juntu and Li, Bocheng and Zhang, Di and Li, Mingzhu and Wu, Wenxuan and Hu, Yingdong and Xie, Junyuan and Guo, Junliang and Wang, Dequan and Gao, Yang},
  booktitle={Robotics: Science and Systems (RSS)},
  year={2026},
  eprint={2602.12978},
  archivePrefix={arXiv}
}

@inproceedings{Petrovich2023TMR,
  title={{TMR}: Text-to-Motion Retrieval Using Contrastive {3D} Human Motion Synthesis},
  author={Petrovich, Mathis and Black, Michael J. and Varol, G{\"u}l},
  booktitle={Proceedings of the IEEE/CVF International Conference on Computer Vision},
  pages={9488--9497},
  year={2023}
}

@inproceedings{Peebles2023DiT,
  title={Scalable Diffusion Models with Transformers},
  author={Peebles, William and Xie, Saining},
  booktitle={Proceedings of the IEEE/CVF International Conference on Computer Vision (ICCV)},
  pages={4195--4205},
  year={2023}
}

@inproceedings{Chen2023MLD,
  title={Executing Your Commands via Motion Diffusion in Latent Space},
  author={Chen, Xin and Jiang, Biao and Liu, Wen and Huang, Zilong and Fu, Bin and Chen, Tao and Yu, Gang},
  booktitle={Proceedings of the IEEE/CVF Conference on Computer Vision and Pattern Recognition (CVPR)},
  pages={18000--18010},
  year={2023}
}

@inproceedings{Bengio2015ScheduledSampling,
  title={Scheduled Sampling for Sequence Prediction with Recurrent Neural Networks},
  author={Bengio, Samy and Vinyals, Oriol and Jaitly, Navdeep and Shazeer, Noam},
  booktitle={Advances in Neural Information Processing Systems (NeurIPS)},
  volume={28},
  year={2015}
}

@inproceedings{Huang2025SelfForcing,
  title={Self Forcing: Bridging the Train-Test Gap in Autoregressive Video Diffusion},
  author={Huang, Xun and Li, Zhengqi and He, Guande and Zhou, Mingyuan and Shechtman, Eli},
  booktitle={Advances in Neural Information Processing Systems (NeurIPS)},
  volume={38},
  year={2025}
}

@inproceedings{Yuan2023PhysDiff,
  title={{PhysDiff}: Physics-Guided Human Motion Diffusion Model},
  author={Yuan, Ye and Song, Jiaming and Iqbal, Umar and Vahdat, Arash and Kautz, Jan},
  booktitle={Proceedings of the IEEE/CVF International Conference on Computer Vision (ICCV)},
  pages={16010--16021},
  year={2023}
}

@inproceedings{Luo2025TDM,
  title={Learning Few-Step Diffusion Models by Trajectory Distribution Matching},
  author={Luo, Yihong and Hu, Tianyang and Sun, Jiacheng and Cai, Yujun and Tang, Jing},
  booktitle={Proceedings of the IEEE/CVF International Conference on Computer Vision (ICCV)},
  pages={17719--17728},
  year={2025}
}

@article{liu2026heft,
  title={{HEFT}: Heavy-Payload Full-size Humanoid Teleoperation with Privileged Motion Guidance and Windowed Payload Curriculum},
  author={Liu, Chenxin and Lu, Qingzhou and Yang, Guangxiao and Shi, Xuanyang and Yang, Chenghan and Guo, Yanjiang and Chen, Jianyu},
  journal={arXiv preprint arXiv:2607.02332},
  year={2026}
}

@inproceedings{Li2021AIST,
  title={{AI} Choreographer: Music Conditioned {3D} Dance Generation with {AIST++}},
  author={Li, Ruilong and Yang, Shan and Ross, David A. and Kanazawa, Angjoo},
  booktitle={Proceedings of the IEEE/CVF International Conference on Computer Vision (ICCV)},
  pages={13401--13412},
  year={2021}
}

@inproceedings{heusel2017fid,
  title={{GANs} Trained by a Two Time-Scale Update Rule Converge to a Local {Nash} Equilibrium},
  author={Heusel, Martin and Ramsauer, Hubert and Unterthiner, Thomas and Nessler, Bernhard and Hochreiter, Sepp},
  booktitle={Advances in Neural Information Processing Systems},
  volume={30},
  year={2017}
}

@article{Ionescu2014Human36M,
  title={{Human3.6M}: Large Scale Datasets and Predictive Methods for {3D} Human Sensing in Natural Environments},
  author={Ionescu, Catalin and Papava, Dragos and Olaru, Vlad and Sminchisescu, Cristian},
  journal={IEEE Transactions on Pattern Analysis and Machine Intelligence},
  volume={36},
  number={7},
  pages={1325--1339},
  year={2014},
  doi={10.1109/TPAMI.2013.248}
}

@inproceedings{Zeng2022SmoothNet,
  title={{SmoothNet}: A Plug-and-Play Network for Refining Human Poses in Videos},
  author={Zeng, Ailing and Yang, Lei and Ju, Xuan and Li, Jiefeng and Wang, Jianyi and Xu, Qiang},
  booktitle={European Conference on Computer Vision},
  year={2022}
}
}

%%%%%%%%% SUPPLEMENTARY MATERIAL
% Submit supplementary material separately.
 % ============================================================
% Supplementary Material
% ============================================================

\clearpage
\appendix

% Reset supplementary counters
\setcounter{section}{0}
\setcounter{figure}{0}
\setcounter{table}{0}
\setcounter{equation}{0}

% Supplementary section numbering: A, B, C...
\renewcommand{\thesection}{\Alph{section}}

% Supplementary figure/table/equation numbering
\renewcommand{\thefigure}{S\arabic{figure}}
\renewcommand{\thetable}{S\arabic{table}}
\renewcommand{\theequation}{S\arabic{equation}}

% Unique hyperref anchors for supplementary material
\renewcommand{\theHsection}{supp.\arabic{section}}
\renewcommand{\theHfigure}{supp.\arabic{figure}}
\renewcommand{\theHtable}{supp.\arabic{table}}
\renewcommand{\theHequation}{supp.\arabic{equation}}

% Supplementary title
\maketitlesupplementary

This supplementary material provides additional technical details and results for MotionRelay. Section~\ref{sec:supp_method} elaborates on the motion representation and key method components, including the temporal motion VAE (Section~\ref{sec:motion_VAE}), multimodal conditional flow Transformer (Section~\ref{sec:flow}), local blending in EAR (Section~\ref{sec:supp_blending}), and transition regularization and physical consistency in CAG (Section~\ref{sec:supp_physical}). Section~\ref{sec:supp_implementation} presents model configurations, training settings, motion tracking policies, and computational requirements. Section~\ref{sec:supp_tracking} defines the evaluation metrics. Section~\ref{sec:supp_realworld} describes real-world deployment, runtime performance, and additional qualitative results.
% A. Additional Method Details
% \section{Additional Method Details}
 \section{Additional Method Implementation Details}
\label{sec:supp_method}

% \subsection{Generative Model Architecture}
% \label{sec:supp_architecture}

\subsection{Motion Representation}
Following~\cite{Huang2026OMG}, we represent each frame of the Unitree G1 motion as a 125-dimensional feature vector:
\begin{equation}
    \mathbf{x}_t =
    [\mathbf{p}_t,\mathbf{r}_t,
    \boldsymbol{\theta}_t,\mathbf{b}_t]
    \in \mathbb{R}^{125},
\end{equation}
where \(\mathbf{p}_t\in\mathbb{R}^3\) denotes the root position, \(\mathbf{r}_t\in\mathbb{R}^6\) represents the root orientation in the 6D rotation representation, \(\boldsymbol{\theta}_t\in\mathbb{R}^{29}\) contains the joint angles, and \(\mathbf{b}_t\in\mathbb{R}^{87}\) concatenates the 3D positions of the 29 non-root body links. Each motion sequence is canonicalized using the root position and heading of the final history frame as the reference. All features are subsequently normalized using training-set statistics.

\subsection{Temporal Motion VAE}
\label{sec:motion_VAE}
To reduce high-frequency artifacts, we employ a temporal variational autoencoder (VAE) to encode motion sequences into compact latent representations. The encoder combines temporal convolutions and self-attention to capture local motion dynamics and long-range temporal dependencies. Given a motion sequence \(\mathbf{X}\in\mathbb{R}^{L\times125}\) of \(L\) frames, we use the posterior mean of the encoder and normalize it to obtain a latent sequence \(\mathbf{Z}\in\mathbb{R}^{L\times64}\). The VAE preserves the original temporal resolution, maintaining frame-wise correspondence between motion and latent features.

We train the VAE to preserve motion fidelity, temporal consistency, and physical plausibility. The training objective is formulated as
\begin{equation}
\begin{aligned}
\mathcal{L}_{\mathrm{VAE}} ={}&
\mathcal{L}_{\mathrm{rec}}
+\lambda_{\mathrm{vel}}\mathcal{L}_{\mathrm{vel}}
+\lambda_{\mathrm{acc}}\mathcal{L}_{\mathrm{acc}}\\
&+\lambda_{\mathrm{boundary}}\mathcal{L}_{\mathrm{boundary}}
+\lambda_{\mathrm{KL}}\mathcal{L}_{\mathrm{KL}}
+\mathcal{L}_{\mathrm{phys}}^{\mathrm{VAE}}.
\end{aligned}
\end{equation}
The reconstruction loss $\mathcal{L}_{\mathrm{rec}}$ and temporal-difference losses $\mathcal{L}_{\mathrm{vel}}$ and $\mathcal{L}_{\mathrm{acc}}$ supervise motion features and their first- and second-order temporal differences, respectively, while $\mathcal{L}_{\mathrm{boundary}}$ provides additional reconstruction supervision at the sequence boundary. The KL loss $\mathcal{L}_{\mathrm{KL}}$ regularizes the approximate posterior toward a standard Gaussian prior, and the physics-aware loss $\mathcal{L}_{\mathrm{phys}}^{\mathrm{VAE}}$ combines motion reconstruction, forward-kinematics consistency, and foot-contact regularization. We set $\lambda_{\mathrm{vel}}=0.5$, $\lambda_{\mathrm{acc}}=0.25$, $\lambda_{\mathrm{boundary}}=2$, and $\lambda_{\mathrm{KL}}=10^{-4}$, with unit weights for the reconstruction and physics-aware losses.

Training proceeds in two stages. We first train the VAE for 10K steps using the above objective, then refine it for another 5K steps with additional peak-error and joint-limit penalties. The peak-error terms emphasize large reconstruction errors in joint positions, velocities, accelerations, and jerks, while the joint-limit penalty discourages violations of the robot’s joint limits. The base objective remains unchanged during refinement. After training, the VAE is frozen throughout motion generator training and distillation.

\subsection{Multimodal Conditional Flow Transformer}
\label{sec:flow}
We adopt a conditional flow-matching Transformer with a shared backbone for text- and music-conditioned motion generation. Bidirectional self-attention captures temporal dependencies within each motion chunk, while modality-specific conditioning incorporates language or music inputs.

Motion history is represented by normalized 125-dimensional motion features, which are mapped directly to history tokens through an MLP. For language conditioning, token-level features from a frozen T5-base encoder~\cite{Raffel2020T5}  are concatenated with the history tokens and incorporated through cross-attention. For music conditioning, frame-aligned 35-dimensional audio features sampled at 50 Hz are encoded by an MLP and injected into each Transformer layer through feature-wise linear modulation (FiLM)~\cite{Perez2018FiLM}. To provide grounding information, we embed four-dimensional features derived from historical root and foot heights and add these embeddings to the corresponding history tokens.

We train the generator using conditional flow matching. Given a clean latent $\mathbf{Z}$, Gaussian noise
$\boldsymbol{\epsilon}\sim\mathcal{N}(0,I)$, and flow time
$\tau\in[0,1]$, we construct the linear interpolation path
$\mathbf{Z}_\tau=(1-\tau)\boldsymbol{\epsilon}+\tau\mathbf{Z}$
and target velocity
$\mathbf{v}^{\star}=\mathbf{Z}-\boldsymbol{\epsilon}$.
The conditional velocity field is trained with the flow-matching objective:
\begin{equation}
    \mathcal{L}_{\mathrm{FM}} =
    \mathbb{E}_{\mathbf{Z},\boldsymbol{\epsilon},\tau}
    \left[
    \left\|
    \mathbf{v}_{\theta}(\mathbf{Z}_{\tau},\tau,\mathbf{H},c)
    -\mathbf{v}^{\star}
    \right\|_{\mathcal{M}}^{2}
    \right],
\end{equation}
where $\mathbf{H}$ denotes the motion-history context, $c$ denotes the language or music condition, and $\|\cdot\|_{\mathcal{M}}^2$ denotes the masked squared error, excluding invalid and known-prefix frames.

To provide additional supervision for latent prediction, we estimate the clean latent as $\hat{\mathbf{Z}}=\mathbf{Z}_\tau+(1-\tau)\mathbf{v}_{\theta}(\mathbf{Z}_\tau,\tau,\mathbf{H},c)$ and apply auxiliary reconstruction and temporal-difference losses:
\begin{equation}
\begin{aligned}
    \mathcal{L}_{\mathrm{aux}} ={}&
    \|\hat{\mathbf{Z}}-\mathbf{Z}\|_{\mathcal{M}}^2\\
    &+0.25\|\Delta\tilde{\mathbf{Z}}-\Delta\mathbf{Z}\|_{\mathcal{M}_1}^2\\
    &+0.25\|\Delta^2\tilde{\mathbf{Z}}-\Delta^2\mathbf{Z}\|_{\mathcal{M}_2}^2,
\end{aligned}
\end{equation}
Here, \(\Delta\) and \(\Delta^2\) denote first- and second-order temporal differences, respectively. To anchor temporal supervision to the known motion prefix, we construct \(\tilde{\mathbf{Z}}\) by replacing the known-prefix frames in \(\hat{\mathbf{Z}}\) with their ground-truth latents. The masks \(\mathcal{M}_1\) and \(\mathcal{M}_2\) select valid first- and second-order temporal differences, respectively, whose endpoints lie in the prediction region.

At inference time, we preserve known motion prefixes through latent inpainting and integrate the learned velocity field using the Euler method. The resulting latents are decoded by the frozen VAE decoder into robot reference motions.

\subsection{Local Blending in EAR}
\label{sec:supp_blending}

To ensure smooth reference updates, EAR applies local blending over a short transition window immediately following the committed prefix. %For root translation and joint angles, we employ cubic Hermite interpolation with endpoint displacements, while root orientation is interpolated using SLERP with smoothstep weighting:
Root positions and joint angles are interpolated using cubic Hermite interpolation with endpoint tangents estimated from adjacent frames, while root orientations are interpolated using spherical linear interpolation (SLERP) with smoothstep weighting:
% \begin{equation}
% \begin{aligned}
% \mathbf{x}_j &=
% \operatorname{Hermite}(\mathbf{x}_0,L\mathbf{v}_0,
% \mathbf{x}_1,L\mathbf{v}_1;u_j),\\
% \mathbf{q}_j &=
% \operatorname{SLERP}(\mathbf{q}_0,\mathbf{q}_1,
% 3u_j^2-2u_j^3),
% \end{aligned}
% \end{equation}
\begin{equation}
\begin{aligned}
\bar{\mathbf{y}}_j &=
\operatorname{Hermite}
\left(
\mathbf{y}_{\mathrm{s}},B\mathbf{d}_{\mathrm{s}},
\mathbf{y}_{\mathrm{e}},B\mathbf{d}_{\mathrm{e}};u_j
\right),\\
\bar{\mathbf{q}}_j &=
\operatorname{SLERP}
\left(
\mathbf{q}_{\mathrm{s}},\mathbf{q}_{\mathrm{e}},
3u_j^2-2u_j^3
\right),
\end{aligned}
\end{equation}
% where $u_j=(j+1)/L$, $L$ is the effective blending length, and the endpoints correspond to the last committed frame and the end of the blending window. The endpoint displacements are estimated from adjacent frames.
where $\mathbf{y}$ concatenates root translation and joint angles, and $\mathbf{q}$ denotes the root orientation as a unit quaternion.
The subscripts $\mathrm{s}$ and $\mathrm{e}$ denote the last frame of the committed prefix and the final frame of the blending window in the newly generated motion, respectively.
For an effective blending length of $B$ frames, $u_j=(j+1)/B$, $j=0,\ldots,B-1$, denotes the normalized interpolation position. The vectors $\mathbf{d}_{\mathrm{s}}$ and $\mathbf{d}_{\mathrm{e}}$ denote per-frame displacements estimated from adjacent frames and are scaled by $B$ to obtain endpoint tangents with respect to $u$.

\subsection{Transition Regularization and Physical Consistency in CAG}
\label{sec:supp_physical}
This subsection details the motion-space regularization objectives introduced in Section 3.3 of the main paper. Transition regularization encourages smooth continuation from the known motion prefix, while physical consistency regularization promotes plausible foot-ground interactions.

\paragraph{Transition Regularization.}
We supervise motion dynamics over the first 12 frames following the known prefix by matching first-, second-, and third-order temporal differences to the ground-truth motion. These differences capture velocity, acceleration, and jerk, respectively, up to frame-rate scaling.

Let \(\mathbf{p}_t\), \(\mathbf{q}_t\), and \(\boldsymbol{\theta}_t\) denote the root position, root orientation as a unit quaternion, and joint angles at frame \(t\), respectively. We express root rotational increments as three-dimensional rotation vectors:
\(\boldsymbol{\omega}_t=\operatorname{AxisAngle}(\mathbf{q}_t\mathbf{q}_{t-1}^{-1})\),
where \(\operatorname{AxisAngle}\) returns a vector whose direction represents the rotation axis and whose magnitude represents the rotation angle. For each temporal order \(k\in\{1,2,3\}\), we define
\begin{equation}
\begin{aligned}
\mathcal{T}_k ={}&
\|\Delta^k\hat{\mathbf{p}}-\Delta^k\mathbf{p}\|_{m^{(k)}}^2\\
&+\|\Delta^{k-1}\hat{\boldsymbol{\omega}}
-\Delta^{k-1}\boldsymbol{\omega}\|_{m^{(k)}}^2\\
&+\|\Delta^k\hat{\boldsymbol{\theta}}
-\Delta^k\boldsymbol{\theta}\|_{m^{(k)}}^2\\
&+\|\Delta^k\hat{\mathbf{P}}^{\mathrm{FK}}
-\Delta^k\mathbf{P}^{\mathrm{GT}}\|_{m^{(k)}}^2.
\end{aligned}
\end{equation}
Here, hats denote predictions, $\Delta$ is the backward temporal difference operator, and $\Delta^0$ is the identity operator. The body positions $\hat{\mathbf{P}}^{\mathrm{FK}}$ are computed from predicted robot configurations through forward kinematics (FK), and $\mathbf{P}^{\mathrm{GT}}$ denotes the corresponding ground-truth body positions. The mask $m^{(k)}$ retains differences that involve only valid frames and end within the transition window. Each masked squared norm averages errors over the selected temporal differences and feature dimensions.

The transition objective assigns larger weights to higher-order dynamics and caps each error term before weighting:
\begin{equation}
\mathcal{L}_{\mathrm{trans}}
=2\min(\mathcal{T}_1,5)
+5\min(\mathcal{T}_2,5)
+10\min(\mathcal{T}_3,5).
\label{eq:supp_transition}
\end{equation}
During cross-chunk training, this objective is applied to the second chunk whenever a nonempty motion prefix is available.

\paragraph{Physical Consistency.}
We regularize foot--ground interactions using collision spheres attached to the foot soles, whose positions are computed through differentiable FK. For sphere $i$, let $\mathbf{s}_{t,i}$ denote its center at frame $t$ and $\rho_i$ its radius. Its ground clearance and horizontal velocity are defined as
\begin{equation}
h_{t,i}=s^z_{t,i}-\rho_i,
\qquad
\mathbf{v}_{t,i}^{xy}
=
f\bigl(\mathbf{s}_{t,i}^{xy}-\mathbf{s}_{t-1,i}^{xy}\bigr),
\end{equation}
where $f=50\,\mathrm{Hz}$ is the motion frame rate. Contact labels are derived from ground-truth motion: a sphere is considered in contact when its ground clearance is at most $0.03\,\mathrm{m}$ and its horizontal speed is at most $0.5\,\mathrm{m/s}$:
\begin{equation}
C_{t,i}=V_t\,
\mathbb{I}[h_{t,i}^{\mathrm{GT}}\leq 0.03]\,
\mathbb{I}[\|\mathbf{v}_{t,i}^{\mathrm{GT},xy}\|_2\leq 0.5],
\end{equation}
where $V_t\in\{0,1\}$ denotes frame validity and $\mathbb{I}[\cdot]$ is the indicator function. We penalize ground penetration, deviations from zero clearance during contact, and horizontal sliding during sustained contact:
\begin{equation}
\begin{aligned}
\mathcal{L}_{\mathrm{pen}} &=
\frac{\sum_t V_t\sum_i [\max(0,-\hat{h}_{t,i})]^2}
{\max(1,\sum_t V_t)},\\
\mathcal{L}_{\mathrm{height}} &=
\frac{\sum_{t,i} C_{t,i}\hat{h}_{t,i}^2}
{\max(1,\sum_{t,i}C_{t,i})},\\
\mathcal{L}_{\mathrm{slide}} &=
\frac{\sum_{t,i}D_{t,i}\|\hat{\mathbf{v}}_{t,i}^{xy}\|_2^2}
{\max(1,\sum_{t,i}D_{t,i})},
\end{aligned}
\end{equation}
where $D_{t,i}=C_{t,i}C_{t-1,i}$ identifies consecutive frames in which the same sphere remains in contact. The penetration loss sums errors over all spheres and averages over valid frames, while the contact height and sliding losses average over the corresponding contact samples. The physical consistency objective is
\begin{equation}
\mathcal{L}_{\mathrm{phys}}
=15\mathcal{L}_{\mathrm{pen}}
+15\mathcal{L}_{\mathrm{height}}
+0.2\mathcal{L}_{\mathrm{slide}}.
\label{eq:supp_physical}
\end{equation}
These terms discourage ground penetration throughout the valid motion chunk and promote stable foot placement during ground-truth contact periods.

% B. Implementation Details

\section{Implementation Details}
\label{sec:supp_implementation}

\subsection{Model Architecture}
Table~\ref{tab:supp_architecture} summarizes the architectural configurations of the temporal VAE and the conditional flow-matching Transformer. The teacher and student flow models share the same architectures, with the student initialized from the pretrained teacher's parameters.

\begin{table}[t]
\centering
\caption{Model architecture configurations of MotionRelay.}
\label{tab:supp_architecture}
\small
\setlength{\tabcolsep}{6pt}
\begin{tabular}{lr}
\toprule
\textbf{Parameter} & \textbf{Value} \\
\midrule
\multicolumn{2}{l}{\textit{Temporal VAE}} \\
Hidden dimension & 512 \\
Encoder / decoder stages & 2 / 2 \\
Residual blocks per stage & 3 \\
Attention heads & 4 \\
\addlinespace[3pt]
\multicolumn{2}{l}{\textit{Flow Matching Transformer}} \\
Transformer blocks & 10 \\
Hidden dimension & 512 \\
Attention heads & 8 \\
MLP expansion ratio & 4 \\
Dropout & 0.1 \\
\bottomrule
\end{tabular}
\end{table}

\subsection{Training Setup}
% The teacher is trained for 305K steps, comprising 250K steps of text-only pretraining, followed by 20K steps of multimodal training, 20K steps of continuation-aware training, and 15K steps of grounding and contact refinement. During CAG training, the prefix length is uniformly sampled from 0 to 30 frames, and generated history is used with a probability of 0.25. For TGD, the endpoint and trajectory supervision weights are set to 1.0 and 0.1, respectively.
We train the teacher for 305K steps across four stages: text-only pretraining (250K steps), multimodal training (20K steps), continuation-aware training (20K steps), and grounding and contact refinement (15K steps). %这里要具体说一下后2个阶段是什么。比如continuation-aware training对应你前面提的loss哪个部分；grounding and contact refinement又是对应的什么。
During continuation-aware training, we apply the transition regularization loss $\mathcal{L}_{\mathrm{trans}}$ (Eq.~\ref{eq:supp_transition}) to align motion dynamics across the prefix boundary.
In the final stage, we incorporate history-derived grounding features as conditioning inputs and increase the weight of the physical consistency loss  $\mathcal{L}_{\mathrm{phys}}$
(Eq.~\ref{eq:supp_physical}) to penalize ground penetration, contact-height deviations, and foot sliding.
During CAG training, the prefix length is sampled uniformly
from the integers $\{0,\ldots,30\}$, and generated motion
history is used with probability $0.25$.
For student training with TGD, the endpoint and trajectory
supervision terms are weighted by $1.0$ and $0.1$, respectively.

\subsection{Motion Tracking Policy}
% \label{sec:supp_tracking}

We adopt MimicLite~\cite{mimiclite2026} for reference motion tracking and use two  tracking policies that share the same architecture but differ in their trained weights.
\begin{itemize}
\item \textbf{Common Tracker for Baseline Comparisons.}
We fine-tune MimicLite on a mixture of its original training data and ground-truth robot motions from the training split.
For all baseline comparisons, every motion generation method, including MotionRelay, is evaluated using this common tracker.
\item \textbf{Adapted Tracker for Full-System Evaluation.} Starting from the common tracker, we further fine-tune the policy on a mixture of ground-truth robot motions and motions generated by Student-4, both drawn from the training split. This additional fine-tuning adapts the tracker to the distribution of generated reference motions. We use the adapted tracker exclusively for the full-system evaluation of MotionRelay.
\end{itemize}
% we use the same tracking policy fine-tuned on ground-truth robot motions from the training split, ensuring that tracking differences do not confound the evaluation of generated motions. To further improve the performance of the complete MotionRelay system, we fine-tune this policy using motions generated by Student-4 from the training split, adapting it to the distribution of generated references. The resulting policy is used in our main system-level experiments, while the ground-truth-trained tracker is retained for baseline comparisons. 

\subsection{Computational Resources and Inference Latency}
% \label{sec:supp_hardware}

All models are trained on four NVIDIA GeForce RTX 4090 GPUs. The wall-clock times for the training loops of the VAE, Teacher-50, and Student-4 are approximately 1.11, 37.88, and 3.61 hours, respectively.

To measure inference latency, we execute eight independent generation requests concurrently on each GPU. This setup is used for the generation latency results reported in the \textit{Efficient Motion Generation} section of the main paper, which compares the inference efficiency of Teacher-50, Teacher-4, Endpoint-only-4, and Student-4.  %在哪里报告的，这里对应的是正文的哪个结果

\section{Evaluation Metrics}
\label{sec:supp_tracking}
% \noindent
% \textbf{Motion Generation Quality.}
\subsection{Motion Generation Quality}
For text-conditioned generation, we use a TMR-based evaluator~\cite{Petrovich2023TMR} trained on paired text--motion data from the HumanML3D training split, using the G1 motion representation as input. For music-conditioned generation, we use kinetic and
geometric features computed from G1 body trajectories obtained via forward kinematics (FK).
% 说明TMR 是否在 G1 数据上训练或微调。kinetic/geometric features 的定义或引用
%对于下面的指标，如果是采用之前的工作提出的指标，加上following XX. 如果是自己提出的，写上we propose XX

\begin{itemize}
\setlength{\itemsep}{2pt}

\item \textbf{Fr\'echet Inception Distance (FID).}
% FID measures the distributional similarity between generated and ground-truth motion features. Let $P_g$ and $P_r$ denote the empirical distributions of generated and ground-truth motion features, respectively, with means $\boldsymbol{\mu}_g$, $\boldsymbol{\mu}_r$ and covariance matrices $\boldsymbol{\Sigma}_g$, $\boldsymbol{\Sigma}_r$. FID is computed as 
Following Heusel et al.~\cite{heusel2017fid}, we compute FID to measure the discrepancy between Gaussian approximations to the generated and ground-truth motion-feature distributions. Let $\boldsymbol{\mu}_g$ and $\boldsymbol{\mu}_r$ denote the corresponding feature means, and
$\boldsymbol{\Sigma}_g$ and $\boldsymbol{\Sigma}_r$ their covariance matrices. We compute:
\begin{equation}
\mathrm{FID}=\|\boldsymbol{\mu}_g-\boldsymbol{\mu}_r\|_2^2+\mathrm{Tr}\bigl(\boldsymbol{\Sigma}_g+\boldsymbol{\Sigma}_r-2(\boldsymbol{\Sigma}_g\boldsymbol{\Sigma}_r)^{1/2}\bigr).
\label{eq:supp_fid}
\end{equation}
Lower FID indicates closer agreement between the generated and ground-truth feature distributions.

\item \textbf{Matching Score (Match).}
Following the text-to-motion evaluation protocol of Guo et al.~\cite{Guo_2022_CVPR}, we compute Matching Score to measure the semantic alignment between text descriptions and generated motions using their Euclidean distances in the shared TMR embedding space. Given $N$ text-motion pairs, let $\mathbf{e}_i^T$ and $\mathbf{e}_i^M$ denote the L2-normalized text and generated motion embeddings of the $i$-th pair, respectively. We compute:
\begin{equation}
\mathrm{Match}=\frac{1}{N}\sum_{i=1}^{N}\|\mathbf{e}_i^T-\mathbf{e}_i^M\|_2,
\label{eq:supp_match}
\end{equation}
where $\|\cdot\|_2$ denotes the Euclidean norm.  Lower scores indicate better text–motion alignment.

\item \textbf{R-Precision (R@3).}
Following Guo et al.~\cite{Guo_2022_CVPR}, we evaluate text--motion semantic alignment using retrieval accuracy in the shared TMR embedding space~\cite{Petrovich2023TMR}. We divide the generated text--motion pairs into batches of 32 samples. For each text query, we rank all candidate motions within the same batch by their Euclidean distances to the text embedding. R@3 is the percentage of queries whose paired generated motion appears among the three nearest candidates. Higher R@3 indicates better text--motion alignment.

% retrieve the most relevant motion from its batch by ranking all candidate motions according to their Euclidean distances from the text embedding. R@3 is computed as the percentage of queries for which the corresponding ground-truth paired motion ranks among the top three retrieved candidates. Higher R@3 indicates better text-motion semantic alignment.

\item \textbf{Kinetic and Geometric FID (FID-K/G).}
Following the kinetic and geometric FID evaluation introduced by Li et al.~\cite{Li2021AIST}, we adapt these metrics to G1 body trajectories obtained via forward kinematics (FK). For FID-K, we extract a 90-dimensional feature vector from 30 root-relative body trajectories by computing the temporal averages of squared horizontal velocity, squared vertical velocity, and acceleration magnitude. For FID-G, we construct a 412-dimensional feature vector from the temporal means and standard deviations of root-relative body positions, skeletal edge lengths, and edge directions. Both metrics use the FID formulation defined in Eq.~\ref{eq:supp_fid}. Lower values indicate closer agreement with the ground-truth feature distributions.

\item \textbf{Beat Alignment (BeatAlign).}
Following the Beat Alignment Score introduced by Li et al.~\cite{Li2021AIST}, BeatAlign measures the temporal alignment between detected audio events and generated motion beats. Motion beats are identified as local minima of the mean body-link speed, with a minimum separation of \(0.25\,\mathrm{s}\). Audio-event frames are selected by thresholding the final channel of the 35-dimensional audio features at \(0.5\). For each audio event, we compute its distance to the nearest motion beat and convert this distance into a Gaussian alignment score:
\begin{equation}
\mathrm{BeatAlign}=\frac{1}{|\mathcal{A}|}\sum_{a\in\mathcal{A}}\exp\left(-\frac{\min_{m\in\mathcal{M}}(a-m)^2}{2\sigma^2}\right),
\label{eq:supp_beat}
\end{equation}
where $\mathcal{A}$ and $\mathcal{M}$ denote the sets of audio-event and motion-beat frame indices, respectively, and $\sigma=3$ frames controls the temporal tolerance. Higher scores indicate better temporal alignment.
\end{itemize}

% \vspace{0.5\baselineskip}
% \noindent
\subsection{Physical Plausibility}
We evaluate generated motion in terms of foot–ground interaction, consistency between root acceleration and foot motion, and motion smoothness. Foot–ground metrics use sole proxies derived from the G1 collision geometry, and body-link positions are computed via forward kinematics (FK). All metrics are evaluated at a frame rate of \(f=50\,\mathrm{Hz}\).

\begin{itemize}
\setlength{\itemsep}{2pt}
\item \textbf{Physical Foot Contact Score (PFC).}
Following Tseng et al.~\cite{Tseng_2023_CVPR}, we adapt PFC to the G1 embodiment. The metric evaluates consistency between root acceleration and foot motion, penalizing simultaneous movement of both feet during substantial root acceleration. We compute:

\begin{equation}
\mathrm{PFC}=10^4\operatorname{Mean}_t\left(\frac{\|\mathbf{a}_t^+\|_2}{\max_s\|\mathbf{a}_s^+\|_2}d_t^L d_t^R\right),
\label{eq:supp_pfc}
\end{equation}
where $\mathbf{a}_t^+$ is the root acceleration with its vertical component clamped to nonnegative values, and $d_t^L$ and $d_t^R$ denote the minimum horizontal frame-to-frame displacements over the body links associated with the left and right feet. Root acceleration is computed using second-order position differences scaled by $f^2$,
whereas foot displacements are computed without frame-rate scaling. The maximum in the denominator is taken over the same motion sequence. Lower PFC indicates greater consistency between root acceleration and foot motion.

\item \textbf{Contact Sliding Speed (C-Slide).}
Following OMG~\cite{Huang2026OMG}, C-Slide measures horizontal foot sliding during ground contact. A foot is classified as being in contact when the bottom height of at least one of its sole proxies lies within $[-0.02,0.12]\,\mathrm{m}$ relative to the ground plane. For foot $b\in\{L,R\}$, the contact indicator is defined as:
\begin{equation}
C_{t,b}=\mathbb{I}\left[\exists k\in\mathcal{S}_b:
-0.02\leq h_{t,k}\leq0.12\right],
\end{equation}
where $\mathcal{S}_b$ denotes the set of sole proxies for foot $b$, and $h_{t,k}$ is the bottom height of proxy $k$. We compute C-Slide as:
\begin{equation}
\mathrm{C\text{-}Slide}=
\frac{
\sum_{t,b}D_{t,b}
\max\limits_{k\in\mathcal{S}_b}
f\|\mathbf{s}^{xy}_{t,k}-\mathbf{s}^{xy}_{t-1,k}\|_2
}{
\max(1,\sum_{t,b}D_{t,b})
},
\end{equation}
where $D_{t,b}=V_tV_{t-1}C_{t,b}C_{t-1,b}$ selects consecutive valid contact frames, $\mathbf{s}^{xy}_{t,k}$ denotes the horizontal position of sole proxy $k$, and $f=50\,\mathrm{Hz}$ is the frame rate. Lower C-Slide indicates less foot sliding during contact.

%We determine foot contact using the heights of its sole proxies, with contact identified when at least one proxy lies within $[-0.02,0.12]$ m of the ground plane. For each pair of consecutive contact frames, we compute the maximum horizontal velocity among the corresponding foot proxies, using position differences scaled by the frame rate $f$. The resulting velocities are averaged over all valid contact intervals and both feet. Lower C-Slide indicates less foot sliding during contact.

\item \textbf{Foot-Ground Error (Ground).}
% Ground measures the vertical deviation of the lowest sole proxy from the ground plane, capturing both foot penetration and excessive separation from the ground. Let $h_{t,k}$ denote the bottom height of sole proxy $k$ at frame $t$, obtained by subtracting its collision-sphere radius from its world-coordinate height. The metric is computed as
Following OMG~\cite{Huang2026OMG}, we measure the absolute height of the lowest sole proxy relative to the ground plane:
\begin{equation}
\mathrm{Ground}=\operatorname{Mean}_t\left|\min_k h_{t,k}\right|,
\label{eq:supp_ground}
\end{equation}
where $h_{t,k}$ denotes the bottom height of sole proxy $k$, computed by subtracting its collision-sphere radius from its world-coordinate height. Lower values indicate better ground-height consistency.

\item \textbf{Body Jerk.}
We adopt a standard jerk-based smoothness measure and compute Body Jerk as the mean magnitude of third-order temporal differences of G1 body-link positions. Given the world-coordinate positions \(\mathbf{p}_{t,j}\) of the 30 G1 body links, we compute:
% measuring rapid changes in body acceleration. Given the world-coordinate positions $\mathbf{p}_{t,j}$ of the 30 G1 body links, we compute the third-order temporal differences and average their magnitudes:
\begin{equation}
\mathrm{BodyJerk}=\operatorname{Mean}_{t,j}\left\|f^3\Delta^3\mathbf{p}_{t,j}\right\|_2,
\label{eq:supp_bodyjerk}
\end{equation}
where $\Delta^3$ denotes the third-order frame-wise difference and $f=50$ Hz. The metric is reported in m/s$^3$, with lower values indicating smoother body motion.

\end{itemize}

% \vspace{0.5\baselineskip}
% \noindent
\subsection{Tracking Fidelity}
Following standard 3D pose and temporal tracking evaluation protocols~\cite{Ionescu2014Human36M,Zeng2022SmoothNet}, we evaluate tracking accuracy using body-position and acceleration errors between executed robot trajectories and their corresponding references. All metrics are computed using the world-coordinate positions of 30 G1 body links obtained through forward kinematics (FK).

\begin{itemize}
\setlength{\itemsep}{2pt}

\item \textbf{Mean Per-Joint Position Error (MPJPE).}
MPJPE measures the average body-link position error between executed and reference motions after removing their respective root translations:
\begin{equation}
\begin{aligned}
\mathrm{MPJPE}
= {}& 1000\operatorname{Mean}_{t,j}
\Bigl\|
(\mathbf{p}_{t,j}^e-\mathbf{p}_{t,\mathrm{root}}^e)\\
&\qquad -
(\mathbf{p}_{t,j}^r-\mathbf{p}_{t,\mathrm{root}}^r)
\Bigr\|_2,
\end{aligned}
\label{eq:supp_mpjpe}
\end{equation}
where  $\operatorname{Mean}_{t,j}$ denotes the arithmetic mean over all evaluated frames $t$ and body links $j$, $\mathbf{p}_{t,j}^e$ and $\mathbf{p}_{t,j}^r$ denote the executed and reference body positions of body link \(j\) at frame \(t\); \(\mathbf{p}_{t,\mathrm{root}}^{e}\) and \(\mathbf{p}_{t,\mathrm{root}}^{r}\) are the corresponding root positions.
Global MPJPE (\textbf{g-MPJPE}) measures the average body-link position error in world coordinates without root alignment, thereby also capturing global translation errors and trajectory drift.
Both metrics are reported in millimeters, with lower values indicating better tracking accuracy.

\item \textbf{Acceleration Error ($E_{\mathrm{acc}}$).}
% Acceleration Error measures the discrepancy in temporal motion dynamics between executed and reference trajectories. We compute the second-order frame-wise differences of each body position and average their Euclidean discrepancies:
Acceleration Error measures the discrepancy between the second-order temporal differences of executed and reference body-link positions:
\begin{equation}
E_{\mathrm{acc}}=1000\operatorname{Mean}_{t,j}\left\|\Delta^2\mathbf{p}_{t,j}^e-\Delta^2\mathbf{p}_{t,j}^r\right\|_2,
\label{eq:supp_eacc}
\end{equation}
where $\Delta^2\mathbf{p}_{t,j}=\mathbf{p}_{t+1,j}-2\mathbf{p}_{t,j}+\mathbf{p}_{t-1,j}$. Temporal differences are computed without frame-rate scaling. The metric is reported in \(\mathrm{mm/frame^2}\), with lower values indicating better agreement in temporal motion dynamics.

\item \textbf{Fall Rate (Fall$^*$).}
We define an evaluation-specific fall proxy (Fall$^*$) to assess execution stability based on sustained excessive root tilt. A sequence is classified as a fall if the angle between the root’s local upward axis and the world vertical exceeds $60^\circ$ for at least 50 consecutive frames, corresponding to 1 s at 50 Hz.

\end{itemize}

% \vspace{0.5\baselineskip}
% \noindent
\subsection{Execution Continuity}
To evaluate motion continuity during asynchronous execution, we propose two boundary-specific evaluation metrics: Root Velocity Discontinuity (Root $\Delta v$) and Transition Jerk (Trans. Jerk). Both metrics are computed from the final reference trajectories at online update boundaries and aggregated over valid update events. For EAR, each boundary $b$ marks the end of the committed prefix and the start of the updated reference segment.

\begin{itemize}
\setlength{\itemsep}{2pt}

\item \textbf{Root Velocity Discontinuity (Root $\Delta v$).}
Root $\Delta v$ measures the change in root translational velocity across each reference-update boundary. 
\begin{equation}
\begin{aligned}
\mathrm{Root}\ \Delta v
= {}& \operatorname{Mean}_{b}
\Bigl[
f\bigl\|
\mathbf{p}_{b+1,\mathrm{root}}
-2\mathbf{p}_{b,\mathrm{root}}\\
&\qquad\qquad
+\mathbf{p}_{b-1,\mathrm{root}}
\bigr\|_2
\Bigr],
\end{aligned}
\label{eq:supp_root_dv}
\end{equation}
where \(\mathbf{p}_{t,\mathrm{root}}\) is the world-coordinate root position at frame \(t\), \(f=50\,\mathrm{Hz}\) is the motion sampling rate, and \(\operatorname{Mean}_b\) denotes the arithmetic mean over valid update boundaries. The metric is reported in \(\mathrm{m/s}\), with lower values indicating smaller root velocity changes across reference updates.

% Given the world-coordinate root positions $\mathbf{r}_{b-1}$, $\mathbf{r}_b$, and $\mathbf{r}_{b+1}$, we compute the difference between consecutive frame-wise velocities:
% \begin{equation}
% \mathrm{Root}\ \Delta v=f\left\|\mathbf{r}_{b+1}-2\mathbf{r}_b+\mathbf{r}_{b-1}\right\|_2,
% \label{eq:supp_root_dv}
% \end{equation}
% where $f=50$ Hz is the frame rate. The metric is reported in m/s, with lower values indicating smoother root motion across reference updates.

\item \textbf{Transition Jerk (Trans. Jerk).}
Transition Jerk measures rapid changes in joint acceleration near reference-update boundaries. For each boundary \(b\), we compute third-order temporal differences of the 29-dimensional joint-angle vector \(\boldsymbol{\theta}_t\) within the 12-frame window \([b-6,b+6)\):
\begin{equation}
\mathrm{TransJerk}
=
\operatorname{Mean}_{b}
\left[
\frac{1}{9}
\sum_{c=b-3}^{b+5}
\left\|
f^3\Delta^3\boldsymbol{\theta}_c
\right\|_2
\right],
\end{equation}
where $\Delta^3$ denotes the third-order frame-wise difference.
Each window contains nine valid difference samples. The metric is reported in \(\mathrm{rad/s^3}\), with lower values indicating smoother joint transitions.
% We compute the third-order temporal differences of the 29D joint-angle vector $\boldsymbol{\theta}_t$ within a 12-frame window $[b-6,b+6)$ centered at each boundary:
% \begin{equation}
% \mathrm{TransJerk}=\operatorname{Mean}_{c}\left\|f^3\Delta^3\boldsymbol{\theta}_c\right\|_2,
% \label{eq:supp_trans_jerk}
% \end{equation}
% where $\Delta^3$ denotes the third-order frame-wise difference, and the mean is taken over nine valid difference samples within the window. The metric is reported in rad/s$^3$, with lower values indicating smoother joint transitions.

\end{itemize}

% \vspace{0.5\baselineskip}
% \noindent
\subsection{Generation Latency (Lat.)}
We measure generation latency as the wall-clock time required to produce a single 250-frame motion chunk. The measurement covers motion-history processing, condition encoding, flow sampling, VAE decoding, and reference post-processing (prefix restoration and local blending).
% We evaluate generation efficiency by measuring the wall-clock time required to generate a single 250-frame motion chunk. The measurement covers the complete planning process, including motion-history processing, condition encoding, flow sampling, VAE decoding, and reference post-processing such as prefix restoration and local blending.

% Real-World Deployment and Demonstrations
\section{Real-World Deployment}
\label{sec:supp_realworld}

\subsection{Hardware and Deployment Setup}
\label{sec:supp_deployment}

We deploy MotionRelay on a Unitree G1 humanoid robot with 29 actuated degrees of freedom (DoFs). The motion generator runs on an external workstation equipped with an Intel Core i9-14900HX CPU and an NVIDIA GeForce RTX 4070 Laptop GPU (8 GB). The tracking policy~\cite{Luo2026SONIC} runs on the robot's onboard NVIDIA Jetson Orin NX (16 GB) using TensorRT. Generated motion references are transmitted over a local network via TCP through an SSH tunnel, with the workstation connected via Ethernet and the robot via Wi-Fi. Onboard communication uses ZeroMQ and Unitree SDK2/Cyclone DDS.

\subsection{Real-World Latency and Runtime Handling}
\label{sec:supp_runtime}

We evaluate MotionRelay's runtime performance during physical robot execution using two latency metrics: \textit{generation latency}, measuring the time required to generate a motion chunk on the workstation, and \textit{end-to-end latency}, measuring the time from request submission to response reception, including communication and scheduling overhead. Table~\ref{tab:realworld_latency} reports the mean and maximum latencies for text- and music-conditioned generation.

\begin{table}[t]
    \centering
    \small
    \caption{\textbf{Real-world runtime statistics.}
    All latencies are measured in seconds during asynchronous generation and physical execution on the Unitree G1.}
    \label{tab:realworld_latency}
    \setlength{\tabcolsep}{6pt}
    \begin{tabular}{lcc}
        \toprule
        \textbf{Metric} & \textbf{Text} & \textbf{Music} \\
        \midrule
        Generation (mean) & 0.0901 & 0.1374 \\
        Generation (max)  & 0.1049 & 0.1486 \\
        \addlinespace[2pt]
        End-to-end (mean)  & 0.1109 & 0.1637 \\
        End-to-end (max)   & 0.1313 & 0.1837 \\
        \bottomrule
    \end{tabular}
\end{table}

No deadline misses were observed during our real-world experiments. To handle potential generation delays, we implement a safety fallback: if a new motion chunk is not received by the deadline, the robot automatically switches from the motion tracking policy to a joystick-controlled locomotion policy, allowing the operator to control the robot's movement using a remote controller.

\subsection{Additional Qualitative Results}
\label{sec:supp_qualitative}

\begin{figure*}[p]
    \centering
    \includegraphics[
        width=\textwidth,
        height=0.90\textheight,
        keepaspectratio
    ]{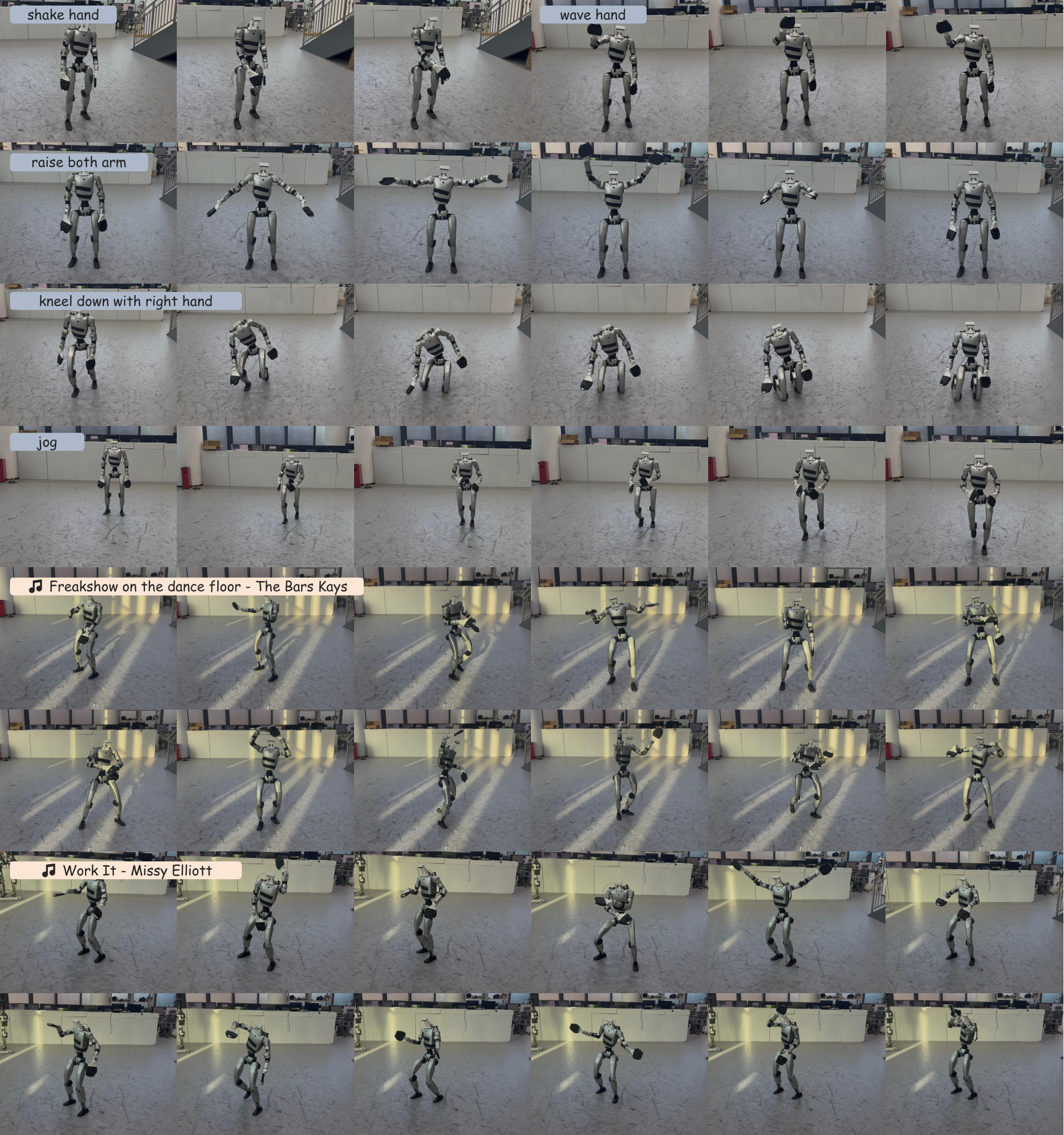}
    \caption{\textbf{Real-world deployment on Unitree G1.}
    Top: Diverse text-conditioned behaviors, including upper-body gestures, whole-body movements, and locomotion.
    Bottom: Continuous music-conditioned dance motions driven by two audio clips.}
    \label{fig:real_world}
\end{figure*}

\begin{figure*}[p]
    \centering
    \includegraphics[
        width=\textwidth,
        height=0.90\textheight,
        keepaspectratio
    ]{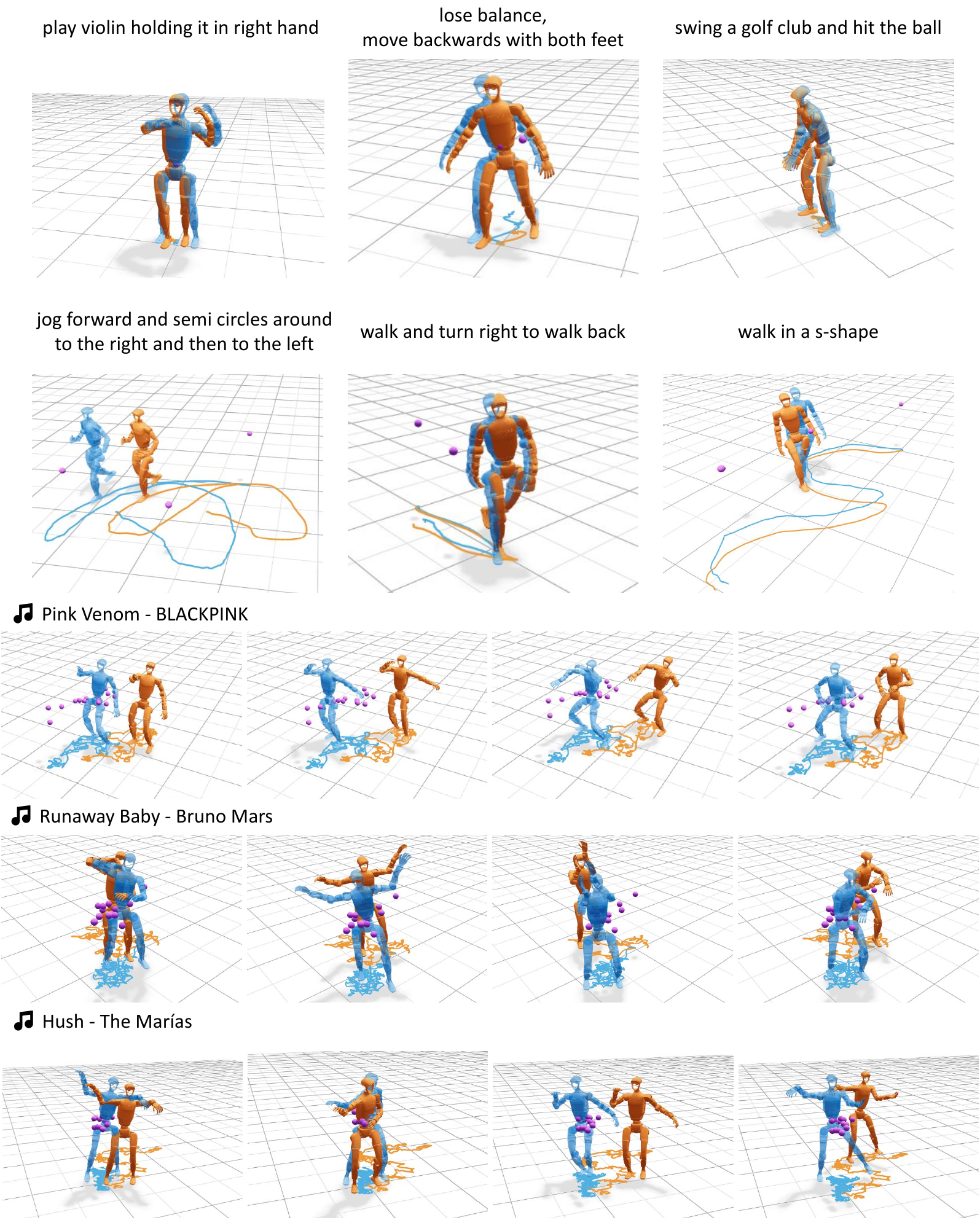}
    \caption{\textbf{Qualitative results in simulation.}
    Top: Diverse text-conditioned motions.
    Bottom: Music-conditioned dance sequences.
    Blue and orange humanoids represent generated reference motions and executed motions, respectively, with ground traces showing their trajectories. Purple markers indicate reference updates through EAR.}
    \label{fig:sim}
\end{figure*}

Figs.~\ref{fig:real_world} and~\ref{fig:sim} present additional qualitative results on the real Unitree G1 robot and in simulation, respectively. We demonstrate diverse text-conditioned behaviors, including upper-body gestures, whole-body movements, and complex locomotion, as well as continuous music-conditioned dance sequences across different songs.

% Flush all pending figures before the bibliography.
\clearpage

\end{document}